%% file: main.tex
\documentclass[journal,onecolumn,10pt]{IEEEtran}

\input{packages}
\input{commands}

\title{\papertitle}
\author{\paperauthors\thanks{Authors are listed alphabetically by surname.}\\[0.35em]
{\normalsize\paperaffiliation}\\[0.15em]
{\small\href{mailto:\erolemail}{\texttt{\erolemail}}\qquad
\href{mailto:\guoemail}{\texttt{\guoemail}}}}
\date{}
\hypersetup{pdftitle={\papertitle},pdfauthor={\paperauthors}}

\begin{document}
\bstctlcite{ieeebibcontrol}
\maketitle

\begin{abstract}
In their recent work, Zhao et al. established fast rates for offline contextual bandits with
forward KL regularization, but left open whether the quadratic dependence
on single-policy coverage in their tabular upper bound is unavoidable.
We answer this question affirmatively and identify the geometry behind
this cost. For $\nstates$ contexts, $\nactions\ge3$ actions, inverse
regularization strength $\invreg$, and coverage budget $\cover$, we show
that the minimax expected regularized suboptimality is
$\Theta(\invreg\nstates\nactions\cover^2/\nsamples)$ when
$\invreg,\cover\ge4$ and
$\nsamples\ge\invreg^2\nstates\lfloor(\nactions-1)/2\rfloor\cover^3$,
with the logging policy and coverage budget known to the learner.
The proof rests on a common Bregman viewpoint. Under bounded density
ratios, forward KL is strongly convex in a norm weighted by the logging
policy; this converts reward estimation error into a matching upper bound.
Conversely, we construct rarely observed pairs of actions whose optimal
ordering is statistically difficult to distinguish. These pairs expose
weakly regularized directions in which estimation uncertainty forces the
same quadratic dependence, even with Bernoulli rewards.
\end{abstract}

\section{Introduction}\label{sec:introduction}

Learning systems must often act before they know which choice is best.
A recommendation platform selects an item, an advertising system an
offer, and an AI assistant a response. Feedback typically reveals what
happened after the chosen action, not what would have happened under an
alternative. How, then, can a system improve its decisions when the
feedback available for learning is so incomplete?

The classical multiarmed bandit problem distills this challenge into a
simple model: a learner repeatedly chooses among arms with unknown
reward distributions and balances immediate reward against exploration
that may improve later choices \citep{lai1985asymptotically}. In practice,
however, the best choice often depends on the situation. \emph{Contextual
bandits} capture this dependence by revealing a \emph{context}, such as a
user's attributes or a request, before the action is selected; a policy
can then choose differently in different contexts
\citep{li2010contextual}. In online learning, the policy can explore as
new feedback arrives. In offline learning, it must instead learn from a
fixed record of contexts, actions, and rewards collected by an earlier
policy \citep{dudik2011doubly,swaminathan2015counterfactual}. As a result,
the actions represented in the training data can differ substantially
from those a better policy would choose when deployed.

This mismatch makes the behavior of the \emph{logging policy} central to
offline learning. In particular, an action that looks promising under a
new policy may have been selected so rarely that its reward is difficult
to estimate. Regularization offers one way to temper this shift. Instead of
maximizing estimated reward alone, the learner penalizes departures from
the logging policy, discouraging reliance on poorly observed actions.
KL regularization is a natural choice for this purpose and is widely used
in language model posttraining, including direct preference optimization
(DPO) and group relative policy optimization (GRPO)
\citep{stiennon2020learning,ouyang2022training,rafailov2023direct,shao2024deepseekmath,wang2024beyondreversekl}.

For offline contextual bandits, \citet{zhao2026forward} analyze the
forward KL penalty $\invreg^{-1}\KL{\logger}{\policy}$, where $\logger$
is the known logging policy and $\invreg$ is the inverse regularization
strength. They quantify how much the regularized optimum $\optpolicy$
can differ from the logger through the \emph{single policy coverage}
coefficient
\[
 \coveropt=\max_{s,a}
       \frac{\optpolicy(a\mid s)}{\logger(a\mid s)}\le\cover.
\]
A larger coefficient means that the optimal policy may place much more
weight on actions that were seldom observed in the log.

For tabular contextual bandits, where the context and action sets are
finite, Zhao et al. show that
$\softO{\invreg(\coveropt)^2\nstates\nactions/\accuracy}$ logged samples
suffice to achieve regularized suboptimality at most $\accuracy$ with
high probability in the fast-rate regime
\citep[Theorem~3.2]{zhao2026forward}, where $\nstates$ and $\nactions$
denote the numbers of contexts and actions, respectively, and
$\widetilde O$ suppresses logarithmic factors. The proof of their
Theorem~4.1 uses a uniform logger and instances with
$\coveropt=\Theta(1)$. It leaves open whether a better algorithm could
avoid the quadratic dependence on coverage in the tabular upper bound.

We show that the quadratic dependence is unavoidable in the tabular fast
rate regime. For $\nactions\ge3$ and $\invreg,\cover\ge4$, the expected
minimax regularized suboptimality over instances with
$\coveropt\le\cover$ is of order
\[
 \frac{\invreg\nstates\nactions\cover^2}{\nsamples}
 \qquad\text{when}\qquad
 \nsamples\ge\invreg^2\nstates
       \lfloor(\nactions-1)/2\rfloor\cover^3.
\]
The worst case ranges over logging policies, although the learner is
given both the logger and the coverage budget. Our lower bound applies
to Bernoulli rewards and arbitrary randomized estimators, while a
coverage constrained empirical optimizer attains the matching expected
upper bound. \Cref{thm:main} states the explicit constants and a
constant probability version of the lower bound.

The proof also explains why coverage enters quadratically. Bregman identities
express policy suboptimality through the forward KL potential, whose
strong convexity under bounded density ratios yields weighted quadratic
bounds. For the upper bound, these bounds relate reward estimation error
to policy performance. For the lower bound, we construct pairs of rarely
observed actions and make it statistically difficult to determine which
should receive more policy mass; the same quadratic geometry converts
that uncertainty into unavoidable regret. A clipping argument extends
the result to unrestricted estimator outputs. The underlying geometry,
including its domain conditions, is developed in
Appendix~\ref{app:original}. Optimal coverage dependence for richer
reward classes and a full account of the other sample size regimes
remain open.

\section{Related work}\label{sec:related}

Offline policy learning must assess policies whose choices may differ
from those recorded in the log. Reward modeling and
propensity weighting offer complementary ways to address this missing
feedback. Doubly robust estimation and counterfactual risk minimization
connect these estimates to policy optimization while controlling the
effect of estimation variance
\citep{dudik2011doubly,swaminathan2015counterfactual}. When the logger
assigns little mass to actions used by a good policy, the resulting
uncertainty motivates pessimistic objectives and explicit coverage
assumptions. Single policy concentrability requires coverage of a target
policy, allowing guarantees under weaker data assumptions than uniform
coverage of an entire policy class
\citep{rashidinejad2021bridging,zhan2022singlepolicy}.

A parallel motivation for regularization comes from language model
posttraining, where optimizing a learned reward can move the policy away
from the distribution on which that reward was estimated. KL penalties
connect policy improvement to a reference model in reinforcement learning
from human feedback and in the objectives underlying DPO and GRPO
\citep{stiennon2020learning,ouyang2022training,rafailov2023direct,shao2024deepseekmath}.
Extensions examine how changing the divergence or using several reference
models alters the objective and its statistical properties
\citep{wang2024beyondreversekl,aminian2025multireference}. Related analyses
also distinguish the intended KL objective from the gradients produced
by practical estimators \citep{tang2025klgradients}. These connections
motivate studying the orientation and geometry of the KL penalty.

A complementary theoretical question is how regularization changes the
number of observations required for policy learning. Fast rates have
been established for trajectory entropy maximization and for KL
regularized contextual bandits and reinforcement learning from human
feedback \citep{tiapkin2023fastrates,zhao2025sharpkl}. For offline
learning, analyses of forward KL, reverse KL, and more general
$f$-divergence penalties study how the attainable guarantees depend on
the regularizer, its strength, and the coverage of the regularized
optimum \citep{zhao2026fdivergence,ji2026offline,zhao2026forward}.
This literature distinguishes two questions: whether regularization
permits a fast statistical rate, and how the coefficient in that rate
depends on the data distribution.

The interaction between regularization and the learning protocol also
appears in adjacent settings. In online bandits and experimental design,
regularization affects the relationship between exploration, regret,
and statistical inference \citep{wang2026greedy,wang2026inference}.
In Markov decision processes, the analysis also involves sequential
rewards and, when the dynamics are unknown, uncertainty in the transition
model
\citep{hao2026offlineq,liu2026sharp,liu2026offline}. Work on distillation
examines how the direction of KL and the choice between sequence and
token level objectives change the training target and optimization
behavior \citep{di2026distillation,strauss2026which}. These settings
highlight the roles of both the divergence and the feedback available
to the learner.

Bregman geometry supplies a common mathematical language for regularized
objectives \citep{bregman1967}. Recent analyses use it in offline policy
learning and in characterizations of regularized regret under online
full information and bandit feedback
\citep{zhao2026fdivergence,lee2026looking}. Our use of this perspective
centers on the relationship between a fixed reference distribution and
the admissible density ratios. Exact Bregman identities express objective
gaps, and weighted strong convexity supplies the quadratic comparisons
used in our statistical upper and lower bounds. \Cref{lem:sc} and
Appendix~\ref{app:original} give the arguments and their precise domain
conditions.

\section{Problem formulation}\label{sec:setting}

\subsection{Observations and objective}

Let $\states$ and $\actions$ be finite sets, with
$|\states|=\nstates$ and $|\actions|=\nactions$. We observe an independent
and identically distributed dataset
$\dataset=\{(\obscontext_i,\obsaction_i,\obsreward_i)\}_{i=1}^{\nsamples}$.
For each observation,
\[
 \obscontext_i\sim\contextlaw,
 \qquad
 \obsaction_i\mid\obscontext_i=s\sim\logger(\cdot\mid s),
\]
and the conditional reward law given
$(\obscontext_i,\obsaction_i)=(s,a)$ is $\obslaw_{sa}$. Its mean is
$\reward_{sa}=\reward(s,a)\in[0,1]$. The known reference policy is also the
logging policy, and $\logger(a\mid s)>0$ for every context and action.
The context distribution $\contextlaw$ is unknown. We restrict attention
to its support, so $\contextlaw_s>0$.

The noise
$\noise_i=\obsreward_i-\reward(\obscontext_i,\obsaction_i)$ is conditionally
mean zero and $1$ subgaussian:
\[
 \EE[\exp(\lambda\noise_i)\mid\obscontext_i,\obsaction_i]
 \le \exp(\lambda^2/2),\qquad \lambda\in\RR.
\]
Thus the reward means lie in $[0,1]$, while the observations may be
unbounded. We state a sharper upper bound for the subclass of observations
that are themselves in $[0,1]$.

Let $\simplex=\{u\in[0,1]^{\nactions}:\sum_a u_a=1\}$, and let
$\policyspace$ be the set of policies from $\states$ to $\simplex$.
We write $\policy_s=\policy(\cdot\mid s)$,
$\policy_{sa}=\policy(a\mid s)$, and $\reward_s=\reward(s,\cdot)$.
For $\policy\in\policyspace$, define
\begin{equation}\label{eq:objective}
 \begin{aligned}
 \objective{\policy}{\reward}
 &=\sum_s\contextlaw_s\left[
       \inner{\reward_s}{\policy_s}
       -\frac1{\invreg}\KL{\logger_s}{\policy_s}\right],\\
 \regret(\policy)&=\objective{\optpolicy}{\reward}-\objective{\policy}{\reward}.
 \end{aligned}
\end{equation}
Here $\invreg>0$ is the inverse regularization strength, and $\optpolicy$
is the unrestricted maximizer over $\policyspace$. For a positive policy,
\[
 \KL{\logger_s}{\policy_s}
 =\sum_a\logger_s(a)\log\frac{\logger_s(a)}{\policy_s(a)}.
\]
All logarithms are natural. A zero policy coordinate gives infinite KL
divergence and infinite suboptimality because the logger and context
probabilities are positive. We also call $\regret$ regret; throughout,
this means the suboptimality of the final output policy.

\subsection{Coverage and minimax risk}

\begin{definition}[Policy coverage]\label{def:coverage}
For a policy $\policy\in\policyspace$, its coverage coefficient relative
to the positive logging policy $\logger$ is
\begin{equation}\label{eq:coverage}
 \coverof{\policy}
 :=\max_{s\in\states,\;a\in\actions}
       \frac{\policy(a\mid s)}{\logger(a\mid s)}.
\end{equation}
For $\cover\ge1$, we say that $\policy$ is $\cover$ covered by $\logger$
if $\coverof{\policy}\le\cover$, equivalently,
$\policy(a\mid s)\le\cover\logger(a\mid s)$ for every $(s,a)$.
The single policy coverage assumption is $\coveropt\le\cover$.
\end{definition}

The condition concerns the optimal regularized policy. It does not impose a
coverage constraint on an arbitrary estimator's output. This distinction
will matter in the lower bound.

Let $\modelclass(\nstates,\nactions,\invreg,\cover)$ be the class of instances
$\instance=(\contextlaw,\logger,(\obslaw_{sa})_{s,a})$ satisfying the preceding
conditions. With $\logger$, $\invreg$, and $\cover$ supplied to the learner,
define
\begin{equation}\label{eq:minimax}
 \minimax_{\nsamples}(\nstates,\nactions,\invreg,\cover)
 :=\inf_{\estpolicy}\;
   \sup_{\instance\in\modelclass(\nstates,\nactions,\invreg,\cover)}
       \EE_{\instance}\bigl[\regret(\estpolicy;\instance)\bigr].
\end{equation}
The infimum is over all measurable estimators, including randomized ones,
that use the data and these supplied quantities. The extra argument in
$\regret(\policy;\instance)$ identifies the instance. The supremum includes
the logging policy, whose realized value is revealed to the learner.
Accordingly, a minimax lower bound asserts the existence of a difficult
logger and reward model within this class.

\section{Main result}\label{sec:main}

We first recall the upper guarantee that motivates the coverage question.
\begin{priorbound}[{\citet[Theorem~3.2]{zhao2026forward}}]
Under the model above, fix a confidence level $\confidence\in(0,1)$.
For sufficiently small accuracy $\accuracy\in(0,1)$, their tabular pessimistic
algorithm, FKL-PCB, uses
\[
 \softO{\frac{\invreg(\coveropt)^2\nstates\nactions}{\accuracy}}
\]
logged samples to return a policy $\estpolicy$ satisfying
\[
 \PP\{\regret(\estpolicy)\le\accuracy\}\ge1-\confidence.
\]
Here $\widetilde O$ suppresses logarithmic factors, including the confidence
dependence. The algorithm does not require $\coveropt$ as an input.
\end{priorbound}

\paragraph*{Open question and its resolution}
The question is whether the worst case risk over instances with
$\coveropt\le\cover$ must scale as
$\invreg\nstates\nactions\cover^2/\nsamples$ in the fast rate regime.
\Cref{thm:main} answers this question affirmatively in the sample range stated
below. Its hard instances have $\coveropt\in[\cover/2,\cover]$.
It also gives a matching expected upper bound when the budget $\cover$ is
supplied to the learner.

\begin{theorem}[Quadratic coverage is necessary]\label{thm:main}
Let $\nstates\ge1$, $\nactions\ge3$, and $\invreg,\cover\ge4$. Put
$\npairs=\lfloor(\nactions-1)/2\rfloor$. If
$\nsamples\ge\invreg^2\nstates\npairs\cover^3$, then
\begin{equation}\label{eq:main}
 \boxed{
 \frac{\invreg\nstates\nactions\cover^2}{32768\nsamples}
 \ \le\ \minimax_{\nsamples}(\nstates,\nactions,\invreg,\cover)
 \ \le\ \frac{\invreg\nstates\nactions\cover^2}{2(\nsamples+1)}.}
\end{equation}
The upper bound needs none of these restrictions: it holds for all
$\nstates,\nactions\ge1$, $\invreg>0$, $\cover\ge1$, and every sample size.
If rewards are almost surely in
$[0,1]$, its denominator improves to $8(\nsamples+1)$, and the same lower
bound holds within that subclass under the lower bound assumptions.
Under those assumptions, for every estimator there is a Bernoulli instance
in the class such that
\begin{equation}\label{eq:probability-lower}
 \PP\!\left\{\regret(\estpolicy)\ge
       \frac{\invreg\nstates\nactions\cover^2}{65536\nsamples}\right\}
 \ge\frac15.
\end{equation}
\end{theorem}

\begin{proof}[Proof sketch]
\Cref{lem:bregman,lem:sc} turn the objective gap into quadratic bounds with
weighted strong convexity modulus $1/(\invreg\cover^2)$, as derived in
\eqref{eq:app:weighted} from the original Hessian argument. For the upper
bound, the empirical optimizer is constrained by the known coverage budget.
Completing the square bounds regret by a weighted reward estimation error.
The conditional mean square error calculation in \eqref{eq:cell-mse} and
the binomial identity \eqref{eq:binomial} then give a contribution of at most
$\invreg\cover^2/[2(\nsamples+1)]$ per context and action pair.

For the lower bound, each context has $\npairs$ rare action pairs. Each pair
has logging mass of order $1/(\npairs\cover)$ and optimal policy mass of
order $1/\npairs$. A relative perturbation $\perturb$ within a pair changes
the reward means by order $\perturb/(\invreg\cover)$. Thus neighboring
hypotheses have data divergence of order
\[
 \frac{\nsamples\perturb^2}
      {\invreg^2\nstates\npairs\cover^3}.
\]
Choose $\perturb$ as in \eqref{eq:hard-family}, making this divergence at
most $4/27$. A testing argument then forces at least
$\nstates\npairs/3$ wrong signs on average. The clipping inequality
\eqref{eq:clipped-sc} makes the quadratic regret bound applicable to every
estimator: each wrong sign costs at least a constant times
$\perturb^2/(\invreg\nstates\npairs\cover)$.
Combining the two scales gives
\[
 \frac{\perturb^2}{\invreg\cover}
 \asymp \frac{\invreg\nstates\npairs\cover^2}{\nsamples}.
\]
\Cref{sec:lower} supplies the displayed constants and converts the same
bounded sign error count into the probability statement.
\end{proof}

The lower bound concerns the actual coverage of the hard instances, since
$\coveropt$ is between $\cover/2$ and $\cover$ throughout the family.
The upper estimator uses the supplied budget $\cover$, while the quoted
FKL-PCB guarantee does not require that budget. These two upper bounds
therefore serve different purposes: one gives a direct expected minimax
comparison, and the other provides the existing adaptive guarantee.

\section{Geometry of the regularized objective}\label{sec:geometry}

The geometric argument has two parts. First, suboptimality is exactly a
Bregman divergence at the true optimum. Second, a coverage constraint gives
a strong convexity bound whose dual norm matches the statistical error of
reward estimation. We keep the first order correction for the constrained
empirical optimizer because its coverage caps may be active.

\subsection{Exact Bregman representations}

We first state the general definition \citep{bregman1967}.

\begin{definition}[Bregman divergence]\label{def:bregman}
Let $\functiondomain\subseteq\RR^{\nactions}$ be open and convex, and let
$\functional:\functiondomain\to\RR$ be differentiable and convex.
Its first order affine approximation at $v\in\functiondomain$ is
\[
 \linearization{\functional}{v}{u}
 :=\functional(v)+\inner{\nabla\functional(v)}{u-v}.
\]
The Bregman divergence generated by $\functional$ is
\begin{equation}\label{eq:bregman-definition}
 \begin{aligned}
 \Breg{\functional}{u}{v}
 &:=\functional(u)-\linearization{\functional}{v}{u}\\
 &=\functional(u)-\functional(v)
   -\inner{\nabla\functional(v)}{u-v},
 \qquad u,v\in\functiondomain.
 \end{aligned}
\end{equation}
The second argument is the point of linearization. Convexity gives
$\Breg{\functional}{u}{v}\ge0$.
\end{definition}

The divergence measures the vertical gap between the functional and its
affine approximation. For vector arguments, restrict the functional to
the line segment joining $v$ to $u$:
\[
 \linefunctional(t):=\functional\bigl(v+t(u-v)\bigr),\qquad
 \Breg{\functional}{u}{v}
 =\linefunctional(1)-\linefunctional(0)-\linefunctional'(0).
\]
Reversing the arguments changes the tangent point, so the divergence need
not be symmetric; \cref{fig:bregman} shows the role of the second argument
as the tangent point.

\begin{figure}[htbp]
\centering
\begin{tikzpicture}[
  scale=2,
  x={(1cm,0.08cm)}, y={(0.45cm,1.1cm)}, z={(0cm,1cm)},
  line cap=round, line join=round,
  every node/.style={font=\small}
]
  \draw[bregman plane] \bregmanplaneboundary;
  \path[fill=white] \bregmansurfaceboundary;
  \begin{scope}
    \clip \bregmansurfaceboundary;
    \draw[bregman hidden] \bregmanplaneboundary;
  \end{scope}
  \draw[bregman surface] \bregmansurfaceboundary;
  \draw[bregman surface]
    plot[domain=-1:1,samples=60,variable=\t]
      ({1.2*\t},{-0.6*\t},{0.864*\t*\t});
  \coordinate (V) at (0,0,0);
  \coordinate (U) at (1.2,-0.6,0.864);
  \coordinate (W) at (1.2,-0.6,0);
  \draw[bregman hidden] (V) -- (W);
  \draw[bregman gap] (U) -- (W)
    node[midway,right=5pt] {$\Breg{\functional}{u}{v}$};
  \fill (V) circle[radius=.95pt];
  \fill (U) circle[radius=.95pt];
  \fill (W) circle[radius=.95pt];
  \node[left=3pt] at (V) {$\graphbasepoint$};
  \node[above right=2pt] at (U) {$\graphevalpoint$};
  \node[below right=2pt] at (W) {$\graphlinearpoint$};
  \node at (-1.8,.45,.6) {$\functional$};
  \node at (-.65,-.72,0) {$\linearizationname{\functional}{v}$};
\end{tikzpicture}
\caption{Bregman divergence above a tangent plane. The convex graph of
$\functional$ touches its affine approximation
$\linearizationname{\functional}{v}$ at
$\graphbasepoint=(v,\functional(v))$. The points
$\graphevalpoint=(u,\functional(u))$ and
$\graphlinearpoint=(u,\linearization{\functional}{v}{u})$ share the same
argument $u$. The vertical segment $\graphevalpoint\graphlinearpoint$ has
height $\Breg{\functional}{u}{v}$. The dashed segment lies in the tangent
plane; the curve through $\graphbasepoint$ and $\graphevalpoint$ is the
restriction of the graph to the line through $v$ and $u$.}
\label{fig:bregman}
\end{figure}

Suppress the context index, so $\logger$ denotes $\logger(\cdot\mid s)$.
Extend the logarithmic potential to positive vectors:
\[
 \potential_{\logger}(u)=\sum_a\logger_a\log\frac{\logger_a}{u_a},
 \qquad
 \regularizer=\invreg^{-1}\potential_{\logger},
 \qquad u\in(0,\infty)^{\nactions}.
\]
On the simplex, $\potential_{\logger}(u)=\KL{\logger}{u}$.
Direct differentiation gives
\begin{equation}\label{eq:explicit-bregman}
 \Breg{\regularizer}{u}{v}
 =\frac1{\invreg}\sum_a\logger_a\bregscalar(u_a/v_a),
 \qquad \bregscalar(t)=t-1-\log t.
\end{equation}

\begin{lemma}[The two regret identities]\label{lem:bregman}
Let $\localobjective{\policy}{\reward}
=\inner{\reward}{\policy}-\regularizer(\policy)$,
and let $\optpolicy$ maximize this objective over $\simplex$.
For every positive policy $u$,
\begin{equation}\label{eq:regret-bregman}
 \localobjective{\optpolicy}{\reward}-\localobjective{u}{\reward}
 =\Breg{\regularizer}{u}{\optpolicy}.
\end{equation}
If $\estpolicy$ maximizes $\localobjective{\cdot}{\rewardhat}$ over a convex subset
$\feasibleset\subseteq\simplex$ containing $\optpolicy$, put
$\error=\reward-\rewardhat$, $\difference=\optpolicy-\estpolicy$, and
\[
 \firstorder
 :=-\inner{\nabla\localobjective{\estpolicy}{\rewardhat}}{\difference}
 \ge0.
\]
Then the local regret satisfies the exact equality
\begin{equation}\label{eq:estimated-bregman}
 \regret(\estpolicy)
 =\inner{\error}{\difference}
  -\Breg{\regularizer}{\optpolicy}{\estpolicy}
  -\firstorder.
\end{equation}
When $\feasibleset=\simplex$, $\firstorder=0$.
\end{lemma}

\begin{proof}
The positive logger forces the unrestricted optimum into the simplex interior,
where
$\reward-\nabla\regularizer(\optpolicy)=\lambda\ones$.
Since $\inner{\ones}{u-\optpolicy}=0$,
\[
 \localobjective{\optpolicy}{\reward}-\localobjective{u}{\reward}
 =\regularizer(u)-\regularizer(\optpolicy)
   -\inner{\reward}{u-\optpolicy}
 =\Breg{\regularizer}{u}{\optpolicy}.
\]
Since
\[
 \localobjective{\estpolicy}{\rewardhat}
 \ge\localobjective{\optpolicy}{\rewardhat}>-\infty,
\]
and every policy with a zero coordinate has value $-\infty$, the maximizer
$\estpolicy$ is positive. Hence
$\nabla\localobjective{\estpolicy}{\rewardhat}$ exists.
Also $\localobjective{u}{\reward}
=\localobjective{u}{\rewardhat}+\inner{\error}{u}$. Thus
\begin{align*}
 \regret(\estpolicy)
 &=\inner{\error}{\difference}
   +\localobjective{\optpolicy}{\rewardhat}
   -\localobjective{\estpolicy}{\rewardhat}\\
 &=\inner{\error}{\difference}
   +\inner{\nabla\localobjective{\estpolicy}{\rewardhat}}{\difference}
   -\Breg{\regularizer}{\optpolicy}{\estpolicy}.
\end{align*}
Constrained first order optimality gives the sign of $\firstorder$.
\end{proof}

Identity \eqref{eq:regret-bregman} is the Bregman form of the gap identity in
\citet[Lemma~D.1]{zhao2026forward}. The term $\firstorder$ keeps
\eqref{eq:estimated-bregman} valid when the estimator has active coverage caps.
For multiple contexts, average these identities with weights $\contextlaw_s$.

In the geometry of \cref{fig:bregman}, take $\functional=\regularizer$,
$v=\optpolicy$, and $u=\estpolicy$. The tangent point is then the
unrestricted true optimum, and the gap is exactly the local regret in
\eqref{eq:regret-bregman}. The opposite divergence in
\eqref{eq:estimated-bregman} uses $\estpolicy$ as its tangent point and
appears together with the correction $\firstorder$.

\subsection{Strong convexity under coverage}

The useful norm assigns larger weight to errors on actions that are rare
under the logger. Its dual assigns precisely the logging probabilities to
squared reward errors. This pairing is what will permit the statistical
upper bound to sum over cells without introducing a minimum logging
probability.

\begin{definition}[Strong convexity]\label{def:strong-convexity}
Let $\functional$ be as in \cref{def:bregman}, let
$\feasibleset\subseteq\functiondomain$ be convex, and let $\modulus>0$.
We say that $\functional$ is $\modulus$ strongly convex on $\feasibleset$
with respect to a norm $\norm{\cdot}$ if
\[
 \Breg{\functional}{u}{v}
 \ge\frac{\modulus}{2}\norm{u-v}^2,
 \qquad u,v\in\feasibleset.
\]
\end{definition}

We prove the required constants directly for
$\potential_{\logger}(u)=\sum_a\logger_a\log(\logger_a/u_a)$ and
$\regularizer=\potential_{\logger}/\invreg$.
Appendix~\ref{app:criteria} gives the equivalent analytic criteria, and
Appendix~\ref{app:density-ratio} gives the original density ratio proof
and its weighted consequence.

For a positive logger, define the dual weighted norms
\[
 \primalnorm{\logger}{v}^2=\sum_a\frac{v_a^2}{\logger_a},
 \qquad
 \dualnorm{\logger}{\error}^2=\sum_a\logger_a\error_a^2,
 \qquad
 \TVnorm{v}=\frac12\sum_a|v_a|.
\]
For $\budget\ge1$, let
\[
 \posbox{\budget}{\logger}
 :=\{u\in(0,\infty)^{\nactions}:u_a\le\budget\logger_a\},
 \qquad
 \covered{\budget}{\logger}:=\posbox{\budget}{\logger}\cap\simplex.
\]
Thus $\covered{\budget}{\logger}$ is the set of positive policies at a
fixed context whose coverage ratios are at most $\budget$. Positivity is
required here by the domain of the logarithmic potential; the coverage
condition itself in \cref{def:coverage} also allows zero coordinates.

\begin{lemma}[Strong convexity under coverage]\label{lem:sc}
On $\posbox{\budget}{\logger}$, the KL potential $\potential_{\logger}$ is
$1/\budget^2$ strongly convex in $\primalnorm{\logger}{\cdot}$.
Equivalently, $\regularizer$ has modulus
$\modulus_{\budget}=1/(\invreg\budget^2)$:
\begin{equation}\label{eq:weighted-sc}
 \Breg{\regularizer}{u}{v}
 \ge\frac1{2\invreg\budget^2}\primalnorm{\logger}{u-v}^2.
\end{equation}
On $\covered{\budget}{\logger}$, $\potential_{\logger}$ is $4/\budget$
strongly convex in TV, so
\begin{equation}\label{eq:tv-sc}
 \Breg{\regularizer}{u}{v}
 \ge\frac2{\invreg\budget}\TVnorm{u-v}^2.
\end{equation}
If only $v\in\posbox{\budget}{\logger}$ is covered, define
$\clippolicy_a=\min\{u_a,\budget\logger_a\}$ for any positive vector $u$.
Then
\begin{equation}\label{eq:clipped-sc}
 \Breg{\regularizer}{u}{v}
 \ge\Breg{\regularizer}{\clippolicy}{v}
 \ge\frac1{2\invreg\budget^2}\primalnorm{\logger}{\clippolicy-v}^2.
\end{equation}
The clipped vector need not sum to one.
\end{lemma}

\begin{proof}
Differentiating the logarithmic potential gives
\[
 \partial_a\potential_{\logger}(u)=-\frac{\logger_a}{u_a},
 \qquad
 \partial_a\partial_b\potential_{\logger}(u)
 =\ind\{a=b\}\frac{\logger_a}{u_a^2}.
\]
For any $u\in\posbox{\budget}{\logger}$ and direction $\direction$,
\begin{equation}\label{eq:hessian}
 \direction^{\mathsf T}\nabla^2\regularizer(u)\direction
 =\frac1{\invreg}\sum_a\frac{\logger_a\direction_a^2}{u_a^2}
 \ge\frac1{\invreg\budget^2}\sum_a\frac{\direction_a^2}{\logger_a}.
\end{equation}
For twice continuously differentiable $\functional$, Taylor's formula
(see \eqref{eq:app:hessian-integral}) gives
\[
 \Breg{\functional}{u}{v}
 =\int_0^1(1-t)(u-v)^{\mathsf T}
   \nabla^2\functional(v+t(u-v))(u-v)\,dt
\]
along every segment in the positive orthant. Apply this to
$\functional=\regularizer$ and use \eqref{eq:hessian}; the integral of $1-t$ is $1/2$.
This proves \eqref{eq:weighted-sc}, including points on a coverage cap.
If also $\sum_a u_a=1$, then
\[
 \sum_a\frac{\logger_a\direction_a^2}{u_a^2}
 \ge\frac1{\budget}\sum_a\frac{\direction_a^2}{u_a}
 \ge\frac1{\budget}\left(\sum_a|\direction_a|\right)^2
 =\frac4{\budget}\TVnorm{\direction}^2,
\]
by the Cauchy Schwarz inequality, proving \eqref{eq:tv-sc}.
The original gradient proof of this TV bound is
\cref{app:thm:ratio}, with $\ratiofloor=1/\budget$.
Finally, clipping changes a
coordinate only if $u_a>\budget\logger_a\ge v_a$.
Since $\bregscalar'(t)=1-1/t\ge0$ for $t\ge1$,
\eqref{eq:explicit-bregman} gives the first inequality in
\eqref{eq:clipped-sc}; the second is \eqref{eq:weighted-sc}.
\end{proof}

\paragraph*{The two quadratics}
Take $\feasibleset=\covered{\cover}{\logger}$ in \cref{lem:bregman} and
$\modulus=1/(\invreg\cover^2)$, the weighted modulus in
\eqref{eq:app:weighted} after division by $\invreg$.
Combining the two Bregman identities with
\cref{lem:sc} gives
\begin{equation}\label{eq:two-quadratics}
 \boxed{
 \frac{\modulus}{2}\primalnorm{\logger}{\difference}^2
 \le\regret(\estpolicy)
 \le\inner{\error}{\difference}
      -\frac{\modulus}{2}\primalnorm{\logger}{\difference}^2.}
\end{equation}
The two weighted norms are dual. Writing
$\error_a\difference_a
=(\sqrt{\logger_a}\,\error_a)(\difference_a/\sqrt{\logger_a})$ and bounding
the resulting Euclidean inner product by the product of Euclidean norms gives
\[
 \inner{\error}{\difference}
 \le\dualnorm{\logger}{\error}\,\primalnorm{\logger}{\difference}.
\]
Inserting this into the upper bound in \eqref{eq:two-quadratics} and
completing the square, $xy-\modulus y^2/2\le x^2/(2\modulus)$ for real $x,y$,
yields
\begin{equation}\label{eq:deterministic-upper}
 \regret(\estpolicy)
 \le\frac1{2\modulus}\dualnorm{\logger}{\error}^2
 =\frac{\invreg\cover^2}{2}\sum_a\logger_a\error_a^2.
\end{equation}
For an arbitrary output outside the covered set, the lower bound is replaced by
\eqref{eq:clipped-sc}. This will allow the statistical lower bound to apply to
every estimator.

\subsection{Full support alone does not give uniform curvature}

The following example isolates the rare action mechanism. Two policies
exchange mass between actions whose reference probabilities vanish. Their
TV distance stays bounded away from zero, while the Jensen gap of the KL
potential tends to zero. Appendix~\ref{app:counterexamples} records this
original construction and the corresponding example with zero reference
probabilities.

\begin{example}[Vanishing TV curvature in dimension three]\label{ex:coverage}
For $0<\exeps<1/3$, consider the full support distributions
\[
 \logger_{\exeps}=(1-2\exeps,\exeps,\exeps),\qquad
 \policy^0_{\exeps}=(1/3,2/3-\exeps,\exeps),\qquad
 \policy^1_{\exeps}=(1/3,\exeps,2/3-\exeps).
\]
The midpoint of the two policies is uniform. Direct substitution gives
\begin{align*}
 &\frac{\potential_{\logger_{\exeps}}(\policy^0_{\exeps})
          +\potential_{\logger_{\exeps}}(\policy^1_{\exeps})}{2}
 -\potential_{\logger_{\exeps}}\!\left(
     \frac{\policy^0_{\exeps}+\policy^1_{\exeps}}{2}\right)
 =\exeps\log\frac1{6\exeps-9\exeps^2}\longrightarrow0,\\
 &\TVnorm{\policy^0_{\exeps}-\policy^1_{\exeps}}
 =\frac23-2\exeps\longrightarrow\frac23.
\end{align*}
A positive TV modulus $\modulus$ uniform over reference distributions would
give a contradictory lower bound for this Jensen gap:
\[
 \frac{\modulus}{8}\TVnorm{\policy^0_{\exeps}-\policy^1_{\exeps}}^2
 \longrightarrow\frac{\modulus}{18}>0.
\]
Indeed, apply the Bregman strong convexity bound to each endpoint and the
midpoint, then average; the linear terms cancel, as in
\cref{app:lem:criteria}. Thus full support alone gives
no positive modulus uniform over reference distributions.
\end{example}

The example concerns uniformity over reference distributions. For an
individual fixed positive reference distribution, the Hessian is positive
and does admit a positive strong convexity bound on the simplex;
\cref{app:thm:ratio} supplies the modulus $4\min_a\logger_a$. The
statistical construction below uses the same kind of rare action pair,
but chooses small perturbations and reward laws so that the alternatives
are also difficult to distinguish from data.

\section{Statistical upper bound}\label{sec:upper}

For each reward mean we use an empirical average with one additional
observation of value $1/2$. This keeps the estimate defined even when a cell
is unobserved and leads to a convenient factor $1/(N+1)$ in its mean square
error. The policy is then chosen by maximizing the estimated objective
within the covered set.

\begin{proof}[Proof of the upper bound in \cref{thm:main}]
For each cell $(s,a)$, let
\[
 \cellcount_{sa}=\sum_{i=1}^{\nsamples}
      \ind\{\obscontext_i=s,\obsaction_i=a\},
 \qquad
 \rewardhat_{sa}
 =\frac{\tfrac12+\sum_{i=1}^{\nsamples}
       \obsreward_i\ind\{\obscontext_i=s,\obsaction_i=a\}}
       {\cellcount_{sa}+1}.
\]
Choose each $\estpolicy_s$ to maximize
$\inner{\rewardhat_s}{\policy_s}
-\invreg^{-1}\KL{\logger_s}{\policy_s}$ over
$\covered{\cover}{\logger_s}$. This maximizer exists, is positive, and is
unique. The objective is upper semicontinuous on the compact set
$\{u\in\simplex:u_a\le\cover\logger_s(a)\}$, equals $-\infty$ exactly where a
coordinate vanishes, and is finite at $\logger_s$, which is feasible because
$\cover\ge1$. Its maximum over this set is therefore attained at a positive
point, that is, in $\covered{\cover}{\logger_s}$; strict concavity gives
uniqueness. This estimator does not need $\contextlaw$.

For $\cover=1$ the only feasible policy is $\logger_s$. For $\cover>1$,
the first order conditions give
\[
 \estpolicy_{sa}=
 \frac{\logger_s(a)}
 {\max\{1/\cover,\,\invreg(\lambda_s-\rewardhat_{sa})\}},
 \qquad \sum_a\estpolicy_{sa}=1.
\]
Indeed, an uncapped coordinate has marginal objective value $\lambda_s$,
and a capped coordinate has marginal value at least $\lambda_s$.
The sum of the displayed fractions is continuous in $\lambda_s$, starts
at $\cover$, and decreases strictly to zero once it falls below $\cover$.
Its unique crossing of one is measurable, since it is the infimum of the
rational arguments at which the sum is at most one.

Because $\optpolicy_s$ is feasible, \eqref{eq:deterministic-upper}, using
the weighted strong convexity bound in \eqref{eq:app:weighted}, gives
\begin{equation}\label{eq:upper-weighted-risk}
 \regret(\estpolicy)
 \le\frac{\invreg\cover^2}{2}
    \sum_{s,a}\contextlaw_s\logger_s(a)
               (\rewardhat_{sa}-\reward_{sa})^2.
\end{equation}
Write $\rewardvar_{sa}
=\Var(\obsreward_i\mid\obscontext_i=s,\obsaction_i=a)$. Since the noise is
conditionally centered, expanding both sides of the subgaussian bound at
$\lambda=0$ gives
$1+\lambda^2\rewardvar_{sa}/2+o(\lambda^2)\le1+\lambda^2/2+o(\lambda^2)$,
so $\rewardvar_{sa}\le1$.
Condition on the design
$\design=(\obscontext_i,\obsaction_i)_{i=1}^{\nsamples}$. Given $\design$,
the rewards are independent with laws $\obslaw_{\obscontext_i\obsaction_i}$,
and
\[
 \rewardhat_{sa}-\reward_{sa}
 =\frac{(1/2-\reward_{sa})
        +\sum_{i=1}^{\nsamples}\noise_i
         \ind\{\obscontext_i=s,\obsaction_i=a\}}
       {\cellcount_{sa}+1}.
\]
The $\cellcount_{sa}$ noise terms in this sum are conditionally independent
and centered, so the cross terms vanish and
\begin{equation}\label{eq:cell-mse}
 \EE\bigl[(\rewardhat_{sa}-\reward_{sa})^2\mid\design\bigr]
 =\frac{\cellcount_{sa}\rewardvar_{sa}+(1/2-\reward_{sa})^2}
        {(\cellcount_{sa}+1)^2}
 \le\frac1{\cellcount_{sa}+1}.
\end{equation}
For $\cellcount\sim\Bin(\nsamples,\cellmass)$, integrating its generating
function gives
\begin{equation}\label{eq:binomial}
 \cellmass\,\EE\frac1{\cellcount+1}
 =\cellmass\int_0^1(1-\cellmass+\cellmass t)^{\nsamples}\,dt
 =\frac{1-(1-\cellmass)^{\nsamples+1}}{\nsamples+1}
 \le\frac1{\nsamples+1}.
\end{equation}
Since $\cellcount_{sa}\sim\Bin(\nsamples,\contextlaw_s\logger_s(a))$,
taking expectations in \eqref{eq:upper-weighted-risk} and applying
\eqref{eq:cell-mse} and then \eqref{eq:binomial} with
$\cellmass=\contextlaw_s\logger_s(a)$ bounds each of the
$\nstates\nactions$ cell terms by $\invreg\cover^2/[2(\nsamples+1)]$.
This proves the upper bound in \eqref{eq:main}.

Rewards in $[0,1]$ satisfy the noise assumption. By Hoeffding's lemma,
$\EE[\exp(\lambda\noise_i)\mid\obscontext_i,\obsaction_i]
\le\exp(\lambda^2/8)\le\exp(\lambda^2/2)$, so instances with
$\obsreward_i\in[0,1]$ form a subclass of
$\modelclass(\nstates,\nactions,\invreg,\cover)$.
For them, $\rewardvar_{sa}\le1/4$ and $(1/2-\reward_{sa})^2\le1/4$. The right side of \eqref{eq:cell-mse}
becomes $1/[4(\cellcount_{sa}+1)]$, giving
\[
 \EE\regret(\estpolicy)
 \le\frac{\invreg\nstates\nactions\cover^2}{8(\nsamples+1)}.
 \qedhere
\]
\end{proof}

\section{Statistical lower bound}\label{sec:lower}

We combine the paired alternatives of
\citet[Appendix~D.1]{zhao2026forward} with a logger that assigns little
mass to a group of actions, as in \citet[Proposition~B.1]{zhao2026forward}
and \citet[Appendix~D.1]{ji2026offline}. We prescribe the optimal policy
mass on each rare pair and then choose the reward means by stationarity.
This keeps coverage fixed across hypotheses while allowing us to vary the
difficulty of identifying the better action in each pair.

Throughout this section, assume $\nstates\ge1$, $\nactions\ge3$,
$\invreg,\cover\ge4$, and
$\nsamples\ge\invreg^2\nstates\npairs\cover^3$, where
$\npairs=\lfloor(\nactions-1)/2\rfloor$. Set
$\ncommon=\nactions-2\npairs\in\{1,2\}$. We use $\ncommon$ common actions
and $\npairs$ rare pairs, indexed by $(j,\sigma)$ with
$j\in[\npairs]$ and $\sigma\in\{-1,+1\}$. Contexts are uniform.

For a sign array $\signs\in\{-1,+1\}^{\nstates\times\npairs}$, define
the logging policy and candidate optimal policy by
\begin{equation}\label{eq:hard-family}
 \begin{aligned}
 \logger_b&=\frac{1-1/\cover}{\ncommon},
 &\policy^{\signs}_{s,b}&=\frac1{2\ncommon}
 &&(b\in[\ncommon]),\\
 \logger_{j,\sigma}&=\frac1{2\npairs\cover},
 &\policy^{\signs}_{s,j,\sigma}
   &=\frac{1+\sigma\signs_{sj}\perturb}{4\npairs},
 &\perturb&=\frac{\invreg}{32}
          \sqrt{\frac{\nstates\npairs\cover^3}{\nsamples}}.
 \end{aligned}
\end{equation}
The common actions hold half of the optimal policy mass, and each rare
pair carries one unknown sign. Choose Bernoulli observations with means
\begin{equation}\label{eq:hard-rewards}
 \reward^{\signs}_{sa}
 =\frac34-\frac{\logger_a}{\invreg\policy^{\signs}_{sa}}.
\end{equation}
Write $\datalaw_{\signs}^{\nsamples}$ for the resulting data law.

\begin{lemma}[Validity and coverage of the hard instances]
\label{lem:hard-instances}
For every sign array $\signs$, the construction
\eqref{eq:hard-family}--\eqref{eq:hard-rewards} defines an instance in
$\modelclass(\nstates,\nactions,\invreg,\cover)$ with reward means in
$[1/4,3/4]$ and unique regularized optimum $\policy^{\signs}$. Its actual
coverage is
\begin{equation}\label{eq:actual-coverage}
 \hardcover:=\max_{s,a}\frac{\policy^{\signs}_{sa}}{\logger_a}
 =\frac{\cover(1+\perturb)}2\le\cover.
\end{equation}
In particular, all hypotheses share the same logging policy and actual
coverage.
\end{lemma}

\begin{proof}
The sample condition gives $0<\perturb\le1/32$, so both policies in
\eqref{eq:hard-family} are positive and normalized. The ratios
$\logger_a/\policy^{\signs}_{sa}$ are at most $2$. Since $\invreg\ge4$,
the reward means therefore belong to $[1/4,3/4]$. Moreover,
\[
 \reward^{\signs}_{sa}
 +\frac{\logger_a}{\invreg\policy^{\signs}_{sa}}=\frac34
 \qquad\text{for every }(s,a).
\]
These are exactly the simplex first order equations; strict concavity
makes $\policy^{\signs}$ the unique optimum. Taking the largest ratio
$\policy^{\signs}_{sa}/\logger_a$ gives \eqref{eq:actual-coverage}.
The logger and uniform context law are positive, and Bernoulli rewards
have $1$ subgaussian noise by Hoeffding's lemma. Thus each hypothesis
belongs to $\modelclass(\nstates,\nactions,\invreg,\cover)$, including
its subclass with rewards in $[0,1]$.
\end{proof}

\begin{lemma}[Regret controls sign errors]\label{lem:regret-sign-errors}
For the family in \cref{lem:hard-instances}, let $\estpolicy$ be any
policy estimator and define the clipped surrogate
\[
 \clippolicy_{sa}
 =\min\{\estpolicy_{sa},\hardcover\logger_a\}.
\]
Decode $\signhat_{sj}=+1$ if
$\clippolicy_{s,j,+}\ge\clippolicy_{s,j,-}$ and
$\signhat_{sj}=-1$ otherwise. If
$\biterrors=\sum_{s,j}\ind\{\signhat_{sj}\ne\signs_{sj}\}$ is the number
of wrong signs, then, for every $\signs$,
\begin{equation}\label{eq:regret-hamming}
 \boxed{
 \regret(\estpolicy;\signs)
 \ge\frac{\perturb^2}
              {2\invreg\nstates\npairs\cover(1+\perturb)^2}\,\biterrors.}
\end{equation}
\end{lemma}

\begin{proof}
If some $\estpolicy_s$ has a zero coordinate, its regret is infinite and
the claim is immediate. Otherwise, \eqref{eq:regret-bregman} and
\eqref{eq:clipped-sc}, with the weighted strong convexity calculation in
\eqref{eq:app:weighted}, give
\begin{equation}\label{eq:lower-quadratic}
 \regret(\estpolicy;\signs)
 =\frac1{\nstates}\sum_s
       \Breg{\regularizer}{\estpolicy_s}{\policy^{\signs}_s}
 \ge\frac1{2\invreg\nstates\hardcover^2}
      \sum_{s,a}\frac{(\clippolicy_{sa}-\policy^{\signs}_{sa})^2}{\logger_a}.
\end{equation}
The surrogate $\clippolicy$ need not be a policy. A wrong sign implies
$\signs_{sj}(\clippolicy_{s,j,+}-\clippolicy_{s,j,-})\le0$, whereas the
true difference is $\signs_{sj}\perturb/(2\npairs)$. Hence, for each
incorrectly decoded pair,
\begin{align}
 \sum_{\sigma\in\{-1,+1\}}
   \frac{(\clippolicy_{s,j,\sigma}
           -\policy^{\signs}_{s,j,\sigma})^2}{\logger_{j,\sigma}}
 &\ge\npairs\cover\left[
       (\clippolicy_{s,j,+}-\clippolicy_{s,j,-})
       -\frac{\signs_{sj}\perturb}{2\npairs}\right]^2
 \ge\frac{\cover\perturb^2}{4\npairs}.\label{eq:wrong-bit-cost}
\end{align}
The first step uses $x^2+y^2\ge(x-y)^2/2$. Summing over the wrong signs
in \eqref{eq:lower-quadratic} and substituting
$\hardcover=\cover(1+\perturb)/2$ proves \eqref{eq:regret-hamming}.
\end{proof}

\begin{lemma}[Unavoidable sign errors]\label{lem:sign-testing}
For the family in \cref{lem:hard-instances}, let $\signhat$ be any
estimator of the sign array, possibly randomized. The number of errors
$\biterrors=\sum_{s,j}\ind\{\signhat_{sj}\ne\signs_{sj}\}$ satisfies
\begin{equation}\label{eq:testing}
 2^{-\nstates\npairs}\sum_{\signs}\EE_{\signs}\biterrors
 \ge\frac{\nstates\npairs}{3}.
\end{equation}
\end{lemma}

\begin{proof}
If $\signs'$ differs from $\signs$ at one bit $(s,j)$, only that context
and pair change. Each affected reward mean changes by
\[
 \rewardsep=\frac{4\perturb}{\invreg\cover(1-\perturb^2)}.
\]
For $p,q\in[1/4,3/4]$, the inequality $\log x\le x-1$ gives
\[
 \KL{\Ber(p)}{\Ber(q)}
 \le\frac{(p-q)^2}{q(1-q)}\le\frac{16}{3}(p-q)^2.
\]
The affected cells have total logging probability
$1/(\nstates\npairs\cover)$. Independence and the conditional KL
decomposition therefore give
\begin{align}
 \KL{\datalaw_{\signs}^{\nsamples}}{\datalaw_{\signs'}^{\nsamples}}
 &\le\frac{16\nsamples}{3\nstates\npairs\cover}\rewardsep^2
 =\frac{256\nsamples\perturb^2}
         {3\invreg^2\nstates\npairs\cover^3(1-\perturb^2)^2}\notag\\
 &\le\frac{4096\nsamples\perturb^2}
         {27\invreg^2\nstates\npairs\cover^3}
 =\frac4{27}.\label{eq:neighbor-kl}
\end{align}
Here $\perturb\le1/2$ suffices for the second line. Pinsker's inequality
gives
\[
 \TV{\datalaw_{\signs}^{\nsamples}}{\datalaw_{\signs'}^{\nsamples}}
 \le\sqrt{2/27}\le1/3.
\]
The sum of the two testing error probabilities is consequently at least
$2/3$. Pairing neighboring sign arrays for each bit and then summing over
bits yields \eqref{eq:testing}. The same bound holds for randomized
estimators, since their auxiliary randomness is independent of the
hypothesis.
\end{proof}

\begin{proof}[Proof of the expected lower bound in \cref{thm:main}]
Fix any policy estimator $\estpolicy$ and use the decoder and error count
$\biterrors$ from \cref{lem:regret-sign-errors}. The instances in \cref{lem:hard-instances}
belong to the minimax class, so combining
\cref{lem:regret-sign-errors,lem:sign-testing} gives
\begin{align*}
 \sup_{\signs}\EE_{\signs}\regret(\estpolicy;\signs)
 &\ge\frac{\perturb^2}{6\invreg\cover(1+\perturb)^2}
 \ge\frac{\perturb^2}{8\invreg\cover}
 =\frac{\invreg\nstates\npairs\cover^2}{8192\nsamples}
 \ge\frac{\invreg\nstates\nactions\cover^2}{32768\nsamples}.
\end{align*}
The second inequality uses $(1+\perturb)^2\le4/3$, and the last uses
$\npairs\ge\nactions/4$. Taking the infimum over estimators proves the
lower bound in \eqref{eq:main}, including for the subclass of bounded
rewards.
\end{proof}

\begin{corollary}[Lower bound with constant probability]
\label{cor:probability-lower}
Under the lower bound assumptions of \cref{thm:main}, for every policy estimator
there is a Bernoulli instance in
$\modelclass(\nstates,\nactions,\invreg,\cover)$ such that
\[
 \PP\!\left\{\regret(\estpolicy)\ge
       \frac{\invreg\nstates\nactions\cover^2}{65536\nsamples}\right\}
 \ge\frac15.
\]
\end{corollary}

\begin{proof}
Fix $\estpolicy$ and use the error count $\biterrors$ from
\cref{lem:regret-sign-errors}. Here $\PP$ includes a uniform prior on
$\signs$, the observations, and any estimator randomness.
Then \cref{lem:sign-testing} and
$0\le\biterrors/(\nstates\npairs)\le1$ imply
\[
 \PP\{\biterrors\ge\nstates\npairs/6\}
 \ge\frac{1/3-1/6}{1-1/6}=\frac15.
\]
On this event, \cref{lem:regret-sign-errors} gives
\[
 \regret(\estpolicy;\signs)
 \ge\frac{\perturb^2}{12\invreg\cover(1+\perturb)^2}
 \ge\frac{\perturb^2}{16\invreg\cover}
 =\frac{\invreg\nstates\npairs\cover^2}{16384\nsamples}
 \ge\frac{\invreg\nstates\nactions\cover^2}{65536\nsamples}.
\]
Averaging over signs gives one fixed instance with the stated
probability, proving \eqref{eq:probability-lower}.
\end{proof}

\section{Discussion}\label{sec:discussion}

The quadratic coverage factor reflects both the geometry of forward KL
and the information available in the logs. By \cref{lem:sc} the weighted
strong convexity modulus is $1/(\invreg\cover^2)$. Equations
\eqref{eq:cell-mse} and \eqref{eq:binomial} bound the expected weighted
squared reward error by $\nstates\nactions/(\nsamples+1)$. In the lower
bound, rare sampling and small reward differences make the alternatives
hard to distinguish. The Bregman gap quantifies the cost of choosing
the wrong allocation of policy mass.

The condition $\nsamples\ge\invreg^2\nstates\npairs\cover^3$ suffices
to keep the perturbations small. The precise transition to other
sample regimes remains open. Our construction uses $\nactions\ge3$
to separate a common action from a rare pair. The upper bound also
holds for one or two actions. The lower bound persists when the learner
knows $\cover$, which the upper procedure uses to define its feasible set.

\Cref{cor:probability-lower} gives a fixed failure probability.
Appendix~\ref{app:extensions} sharpens the curvature bounds and extends
the tabular result to a range of confidence levels for known $\cover$.
For structured reward classes, dependencies among reward means may
exclude some of the sign patterns used here. A corresponding lower
bound would have to respect these dependencies and account for the
complexity of the class.

\section{Conclusion}\label{sec:conclusion}

We establish matching expected minimax bounds with quadratic coverage
dependence for tabular offline contextual bandits with forward KL
regularization in the stated large sample regime. The lower bound already
holds for Bernoulli rewards, known logging policies, and known coverage
budgets, and it also yields a constant probability statement. The proof
combines an exact Bregman representation, the strong convexity arguments
in Appendix~\ref{app:original}, a clipping argument for arbitrary outputs,
and statistical testing on rare action pairs. This explains why the
quadratic coverage factor persists
even when the learner has enough data for a fast rate. A fuller
characterization across sample regimes and an extension to structured
reward classes are natural next questions.

\section*{Acknowledgements}

The initial question about the strong convexity of $q\mapsto\KL{P}{q}$
for fixed $P$ was posed by Yury Polyanskiy in 2024
\citep{polyanskiy2024communication}. The authors developed the original arguments
and counterexamples that year. Appendix~\ref{app:original} presents them
with the qualifications used here. The authors
recognized the connection to \citet{zhao2026forward} when the NeurIPS
2026 spotlight papers were announced. ChatGPT Astra adapted those
arguments to offline contextual bandits and subsequently derived the
refinements in Appendix~\ref{app:extensions}.

\clearpage
\appendices
\numberwithin{equation}{section}
\section{The original strong convexity arguments}\label{app:original}

This appendix collects the finite alphabet arguments and counterexamples
developed by the authors in 2024 in response to a question posed by Yury
Polyanskiy \citep{polyanskiy2024communication}. We use the notation and
total variation normalization of this paper. The gradient and Hessian proofs are given
with explicit domain conditions. The harmonic mean calculation and the
proposed coordinatewise necessary condition require the qualifications
in \cref{app:prop:harmonic,app:ex:necessity}.

\subsection{Analytic criteria}\label{app:criteria}

Let $\alphabetdim\ge2$ and
$\openpsimplex=\{q\in(0,1)^{\alphabetdim}:\sum_iq_i=1\}$.
For a probability vector $\refdist$, define
\[
 \potential_{\refdist}(q)
 =\sum_{i:\refdist_i>0}\refdist_i\log\frac{\refdist_i}{q_i},
 \qquad
 \TVnorm{w}=\frac12\sum_i|w_i|.
\]
The same formula defines a smooth convex function on the positive orthant,
including when some coordinates of $\refdist$ vanish. Its derivatives are
\begin{equation}\label{eq:app:hessian}
 \partial_i\potential_{\refdist}(q)=-\frac{\refdist_i}{q_i},
 \qquad
 \nabla^2\potential_{\refdist}(q)
 =\Diag\left(\frac{\refdist_i}{q_i^2}\right)_{i=1}^{\alphabetdim}.
\end{equation}

\begin{appendixlemma}[Equivalent strong convexity criteria]\label{app:lem:criteria}
Let $\feasibleset$ be convex, and let $\functional$ be convex and continuously
differentiable on an open neighborhood of $\feasibleset$.
For $\modulus\ge0$, the following conditions are equivalent, for every
$u,v\in\feasibleset$ and $t\in[0,1]$:
\begin{align*}
 &(1-t)\functional(v)+t\functional(u)
   -\functional\bigl(v+t(u-v)\bigr)
   \ge\frac{\modulus}{2}t(1-t)\norm{u-v}^2,\\
 &\Breg{\functional}{u}{v}\ge\frac{\modulus}{2}\norm{u-v}^2,\\
 &\inner{\nabla\functional(u)-\nabla\functional(v)}{u-v}
   \ge\modulus\norm{u-v}^2.
\end{align*}
If $\feasibleset$ is relatively open in its affine hull and $\functional$
is twice continuously differentiable, these conditions are also equivalent
to
\[
 w^\top\nabla^2\functional(q)w\ge\modulus\norm{w}^2
\]
for every $q\in\feasibleset$ and every direction $w$ parallel to that affine hull.
On the probability simplex, the directions satisfy $\inner{\ones}{w}=0$.
\end{appendixlemma}

\begin{proof}
Divide the first inequality by $t$ and let $t\downarrow0$ to obtain the
second. Conversely, apply the second inequality to the two endpoints with
base point $v+t(u-v)$ and take their weighted sum. The gradient terms
cancel, and the squared distances contribute $t(1-t)\norm{u-v}^2$.

Adding the two Bregman inequalities gives the third condition. For the
reverse implication, put $d=u-v$. For $t>0$, the third condition applied
to $v+td$ and $v$ gives
\[
 \inner{\nabla\functional(v+td)-\nabla\functional(v)}{d}
 \ge\modulus t\norm{d}^2.
\]
Integrating over $t\in[0,1]$ yields the second condition. Differentiating
the third condition along a feasible line gives the Hessian condition.
Conversely, the identity
\begin{equation}\label{eq:app:hessian-integral}
 \Breg{\functional}{u}{v}
 =\int_0^1(1-t)\,
 d^\top\nabla^2\functional(v+td)d\,dt
\end{equation}
converts the Hessian condition into the second condition.
\end{proof}

\subsection{The two original counterexamples}\label{app:counterexamples}

\begin{appendixexample}[A reference distribution with zero coordinates]
\label{app:ex:zeros}
Without full support of the reference distribution, strict convexity can
fail. For $0<\exeps<1/3$, take
\[
 \refdist=(1,0,0),\qquad
 q_0=\left(\frac13,\frac13+\exeps,\frac13-\exeps\right),\qquad
 q_1=\left(\frac13,\frac13-\exeps,\frac13+\exeps\right).
\]
Every mixture $q_t=(1-t)q_0+tq_1$ has first coordinate $1/3$. Hence
\[
 \potential_{\refdist}(q_t)=\log3,\qquad 0\le t\le1.
\]
The endpoints are distinct, so the function is not strictly convex on this
segment and has no positive strong convexity modulus there.
\end{appendixexample}

\begin{appendixexample}[No modulus uniform over positive references]
\label{app:ex:positive}
There is no positive TV strong convexity modulus that works uniformly over
all positive reference distributions, even on an alphabet of size three.
For $0<\exeps<1/3$, set
\[
 \refdist_{\exeps}=(1-2\exeps,\exeps,\exeps),\qquad
 q_0=\left(\frac13,\frac23-\exeps,\exeps\right),\qquad
 q_1=\left(\frac13,\exeps,\frac23-\exeps\right).
\]
Their midpoint is $\bar q=(1/3,1/3,1/3)$. Symmetry gives
$\potential_{\refdist_{\exeps}}(q_0)=\potential_{\refdist_{\exeps}}(q_1)$,
and cancellation of the logarithmic terms gives the exact midpoint gap
\begin{equation}\label{eq:app:midpoint-gap}
 \begin{aligned}
 \jensengap_{\exeps}
 &:=\frac12\potential_{\refdist_{\exeps}}(q_0)
   +\frac12\potential_{\refdist_{\exeps}}(q_1)
   -\potential_{\refdist_{\exeps}}(\bar q)\\
 &=\exeps\log\frac1{6\exeps-9\exeps^2}
 \longrightarrow0.
 \end{aligned}
\end{equation}
At the same time,
\[
 \TVnorm{q_0-q_1}=\frac23-2\exeps\longrightarrow\frac23.
\]
A uniform modulus $\modulus>0$ would require
$\jensengap_{\exeps}\ge(\modulus/8)\TVnorm{q_0-q_1}^2
\longrightarrow\modulus/18>0$, a contradiction.
\end{appendixexample}

The gap in \eqref{eq:app:midpoint-gap} is of order
$\exeps\log(1/\exeps)$. The reference distribution varies with $\exeps$.
For each fixed positive $\refdist$, a positive modulus does exist:
\cref{app:thm:ratio} applies with $\ratiofloor=\min_i\refdist_i>0$, since
$\refdist_i\ge\ratiofloor q_i$ for every probability vector $q$.
Thus \cref{app:ex:positive}, which also appears in \cref{ex:coverage},
concerns uniformity over the reference distribution.

\subsection{The original density ratio argument}\label{app:density-ratio}

\begin{appendixtheorem}[Strong convexity from a density ratio bound]
\label{app:thm:ratio}
Let $\refdist$ be positive, let $\ratiofloor>0$, and let
$\feasibleset\subseteq\openpsimplex$ be convex. Suppose that
\[
 \refdist_i\ge\ratiofloor q_i
 \quad\text{for every }q\in\feasibleset\text{ and every }i.
\]
Then $\potential_{\refdist}$ is $4\ratiofloor$ strongly convex in total
variation on $\feasibleset$. In particular,
\begin{equation}\label{eq:app:tv-bound}
 \Breg{\potential_{\refdist}}{q_0}{q_1}
 \ge2\ratiofloor\TVnorm{q_0-q_1}^2,
 \qquad q_0,q_1\in\feasibleset.
\end{equation}
\end{appendixtheorem}

\begin{proof}
Set $d=q_0-q_1$. The gradient formula in \eqref{eq:app:hessian} gives
\begin{align*}
 \inner{\nabla\potential_{\refdist}(q_0)
       -\nabla\potential_{\refdist}(q_1)}{d}
 &=\sum_i\refdist_i
       \left(\frac1{q_{1i}}-\frac1{q_{0i}}\right)d_i\\
 &=\sum_i\frac{\refdist_i d_i^2}{q_{0i}q_{1i}}
 \ge\ratiofloor\sum_i\frac{d_i^2}{q_{1i}}\\
 &\ge\ratiofloor\left(\sum_i|d_i|\right)^2
 =4\ratiofloor\TVnorm{d}^2.
\end{align*}
The last inequality is Cauchy Schwarz and uses $\sum_iq_{1i}=1$.
Since this holds for every pair in the convex domain,
\cref{app:lem:criteria} proves the claim. A density ratio bound at two
endpoints also holds on their entire segment, so the same argument applies
to that segment.
\end{proof}

\paragraph*{Connection to the present proof}
At one context, take $\alphabetdim=\nactions$ and $\refdist=\logger$.
Setting $\ratiofloor=1/\budget$ recovers the TV constant $4/\budget$ in
\cref{lem:sc}. For the present statistical application, we derive the
following weighted bound from the Hessian in the 2024 note. Whenever
$0<u_i,v_i\le\budget\refdist_i$, put $d=u-v$ and $q_t=v+td$. Then
\begin{equation}\label{eq:app:weighted}
 \begin{aligned}
 \Breg{\potential_{\refdist}}{u}{v}
 &=\int_0^1(1-t)
      \sum_i\frac{\refdist_i d_i^2}{q_{t,i}^2}\,dt\\
 &\ge\frac1{2\budget^2}\sum_i\frac{(u_i-v_i)^2}{\refdist_i}.
 \end{aligned}
\end{equation}
The vectors need not be normalized. Dividing by $\invreg$ gives
\eqref{eq:weighted-sc}. This weighted corollary makes explicit the link
between the original Hessian argument and the present statistical proof.

\subsection{What the harmonic mean condition establishes}\label{app:harmonic}

The working note's harmonic mean calculation yields the following
statement about a pair of endpoints.

\begin{appendixproposition}[A symmetrized Bregman bound]
\label{app:prop:harmonic}
For positive scalars, write $\harmonic{x}{y}=2xy/(x+y)$.
Let $\ratiofloor>0$, let $\refdist,q_0,q_1$ be positive probability vectors, and suppose
$\refdist_i\ge\ratiofloor\harmonic{q_{0i}}{q_{1i}}$ for every $i$.
Then
\[
 \Breg{\potential_{\refdist}}{q_0}{q_1}
 +\Breg{\potential_{\refdist}}{q_1}{q_0}
 \ge4\ratiofloor\TVnorm{q_0-q_1}^2.
\]
\end{appendixproposition}

\begin{proof}
With $d=q_0-q_1$, the sum of the two Bregman divergences equals
\begin{align*}
 \inner{\nabla\potential_{\refdist}(q_0)
       -\nabla\potential_{\refdist}(q_1)}{d}
 &=\sum_i\frac{\refdist_i d_i^2}{q_{0i}q_{1i}}\\
 &\ge2\ratiofloor\sum_i\frac{d_i^2}{q_{0i}+q_{1i}}\\
 &\ge2\ratiofloor
      \frac{(\sum_i|d_i|)^2}{\sum_i(q_{0i}+q_{1i})}
 =4\ratiofloor\TVnorm{d}^2.
\end{align*}
\end{proof}

\paragraph*{Why the domain quantifier matters}
The harmonic mean condition at a single pair of endpoints guarantees no
positive TV modulus depending only on $\ratiofloor$ along their segment.
For each fixed positive $\refdist$, the bound $4\min_i\refdist_i$ still applies.
The family in \cref{app:ex:positive} satisfies the harmonic mean
condition with the fixed value $\ratiofloor=1/2$. On either rare coordinate,
\[
 \frac12\harmonic{2/3-\exeps}{\exeps}
 =\exeps-\frac32\exeps^2\le\exeps,
\]
and the first coordinate also satisfies the condition. Nevertheless,
\eqref{eq:app:midpoint-gap} rules out the $2\ratiofloor=1$ strong convexity
conclusion stated in the working note. If the harmonic condition is imposed
for every pair in a convex domain, its diagonal cases $q_0=q_1=q$ reduce
to $\refdist_i\ge\ratiofloor q_i$, and \cref{app:thm:ratio} applies.

\subsection{Necessary conditions on the simplex tangent space}\label{app:necessity}

By \cref{app:lem:criteria}, TV strong convexity with modulus $\modulus$ on
the positive simplex requires
\begin{equation}\label{eq:app:tangent-necessity}
 \sum_i\frac{\refdist_i w_i^2}{q_i^2}
 \ge\modulus\TVnorm{w}^2
 \quad\text{whenever }\inner{\ones}{w}=0.
\end{equation}
Taking $w=e_i-e_j$ gives the necessary consequence
\[
 \frac{\refdist_i}{q_i^2}+\frac{\refdist_j}{q_j^2}\ge\modulus,
 \qquad i\ne j.
\]
The restriction to zero sum directions is essential. The working note's
stronger claim of a universal coordinatewise bound
$\refdist_i/q_i^2\ge c\modulus$ is false.

\begin{appendixexample}[Individual coordinates need no uniform lower bound]
\label{app:ex:necessity}
Let $\refdist_{\exeps}=(\exeps,1-\exeps)$, with $0<\exeps<1$, and
$q(t)=(t,1-t)$, with $0<t<1$. For
$f_{\exeps}(t)=\potential_{\refdist_{\exeps}}(q(t))$,
\[
 f_{\exeps}''(t)
 =\frac{\exeps}{t^2}+\frac{1-\exeps}{(1-t)^2}\ge1.
\]
Since $\TVnorm{q(t)-q(s)}=|t-s|$, the function is $1$ strongly convex in
TV on the entire positive binary simplex. At $q=(1/2,1/2)$, however,
$\refdist_{\exeps,1}/q_1^2=4\exeps\to0$. Thus no absolute $c>0$ can
give the claimed coordinatewise necessary condition.
\end{appendixexample}

The proposed Rayleigh quotient argument in the working note omits the
remaining coordinates. For a diagonal matrix $D$ and the zero sum vector
$w=(1,-1/(\alphabetdim-1),\ldots,-1/(\alphabetdim-1))$, the actual quotient is
\[
 \frac{w^\top Dw}{w^\top w}
 =\frac{D_{11}+(\alphabetdim-1)^{-2}\sum_{j>1}D_{jj}}
        {1+(\alphabetdim-1)^{-1}}.
\]
The extra terms cannot be discarded uniformly. Also, with the present TV
convention, the valid comparison on zero sum vectors is
$\TVnorm{w}^2\ge\norm{w}_2^2/2$.

\clearpage
\input{refinements}
\clearpage
\bibliographystyle{IEEEtranN}
\bibliography{references}

\end{document}

%% file: packages.tex
\usepackage[T1]{fontenc}
\usepackage{amsmath,amssymb,amsthm,mathtools}
\usepackage{aliascnt}
\usepackage{tikz}
\usetikzlibrary{arrows.meta}
\usepackage{microtype}
\usepackage[numbers,sort&compress]{natbib}
\usepackage[hidelinks]{hyperref}
\usepackage[nameinlink,noabbrev]{cleveref}

%% file: commands.tex
\newcommand{\EE}{\mathbb{E}}
\newcommand{\PP}{\mathbb{P}}
\newcommand{\RR}{\mathbb{R}}
\newcommand{\softO}[1]{\widetilde{O}\!\left(#1\right)}
\newcommand{\ind}{\mathbf{1}}
\newcommand{\ones}{\mathbf{1}}
\newcommand{\KL}[2]{\mathrm{KL}\!\left(#1\,\middle\|\,#2\right)}
\newcommand{\Breg}[3]{B_{#1}\!\left(#2,#3\right)}
\newcommand{\linearizationname}[2]{L_{#1,#2}}
\newcommand{\linearization}[3]{\linearizationname{#1}{#2}\!\left(#3\right)}
\newcommand{\functional}{G}
\newcommand{\functiondomain}{\mathcal{U}}
\newcommand{\linefunctional}{\varphi}
\newcommand{\feasibleset}{\mathcal{K}}
\newcommand{\graphbasepoint}{V}
\newcommand{\graphevalpoint}{U}
\newcommand{\graphlinearpoint}{W}
\newcommand{\TV}[2]{\operatorname{TV}\!\left(#1,#2\right)}
\newcommand{\TVnorm}[1]{\left\lVert #1\right\rVert_{\mathrm{TV}}}
\newcommand{\inner}[2]{\left\langle #1,#2\right\rangle}
\newcommand{\norm}[1]{\left\lVert #1\right\rVert}
\newcommand{\primalnorm}[2]{\left\lVert #2\right\rVert_{(#1)^{-1}}}
\newcommand{\dualnorm}[2]{\left\lVert #2\right\rVert_{#1}}

\DeclareMathOperator{\Ber}{Bern}
\DeclareMathOperator{\Bin}{Bin}
\DeclareMathOperator{\Var}{Var}
\DeclareMathOperator{\Diag}{diag}

\newcommand{\alphabetdim}{K}
\newcommand{\openpsimplex}{\Delta_{\alphabetdim}^{\circ}}
\newcommand{\refdist}{P}
\newcommand{\ratiofloor}{a}
\newcommand{\jensengap}{\mathcal{J}}
\newcommand{\harmonic}[2]{H\!\left(#1,#2\right)}

\newcommand{\nstates}{S}
\newcommand{\nactions}{A}
\newcommand{\nsamples}{n}
\newcommand{\invreg}{\eta}
\newcommand{\cover}{C}
\newcommand{\coverof}[1]{C^{#1}}
\newcommand{\coveropt}{\coverof{\optpolicy}}
\newcommand{\accuracy}{\epsilon}
\newcommand{\confidence}{\delta}
\newcommand{\states}{\mathcal{S}}
\newcommand{\actions}{\mathcal{A}}
\newcommand{\simplex}{\Delta(\actions)}
\newcommand{\policyspace}{\Delta(\actions\mid\states)}
\newcommand{\contextlaw}{\rho}
\newcommand{\logger}{\pi^{\mathrm{ref}}}
\newcommand{\reward}{r}
\newcommand{\rewardhat}{\widehat{r}}
\newcommand{\rewardvar}{\sigma^2}
\newcommand{\obslaw}{\nu}
\newcommand{\dataset}{\mathcal{D}}
\newcommand{\obscontext}{s}
\newcommand{\obsaction}{a}
\newcommand{\obsreward}{r}
\newcommand{\noise}{\varepsilon}
\newcommand{\cellcount}{N}
\newcommand{\cellmass}{w}
\newcommand{\design}{X}
\newcommand{\instance}{\mathcal{I}}
\newcommand{\modelclass}{\mathfrak{M}}
\newcommand{\minimax}{\mathfrak{R}}

\newcommand{\policy}{\pi}
\newcommand{\optpolicy}{\pi^\star}
\newcommand{\estpolicy}{\widehat{\pi}}
\newcommand{\clippolicy}{z}
\newcommand{\objective}[2]{J_{\mathrm{FKL}}\!\left(#1;#2\right)}
\newcommand{\localobjective}[2]{\objective{#1}{#2}}
\newcommand{\regret}{\operatorname{SubOpt}_{\mathrm{FKL}}}
\newcommand{\potential}{F}
\newcommand{\regularizer}{h}
\newcommand{\bregscalar}{\psi}
\newcommand{\error}{g}
\newcommand{\difference}{d}
\newcommand{\direction}{w}
\newcommand{\firstorder}{\Gamma}
\newcommand{\modulus}{\mu}
\newcommand{\budget}{B}
\newcommand{\covered}[2]{\mathcal{Q}_{#1}(#2)}
\newcommand{\posbox}[2]{\mathcal{B}_{#1}(#2)}

\newcommand{\exeps}{\varepsilon}
\newcommand{\npairs}{m}
\newcommand{\ncommon}{k}
\newcommand{\perturb}{\gamma}
\newcommand{\signs}{\theta}
\newcommand{\signhat}{\widehat{\theta}}
\newcommand{\hardcover}{C_0}
\newcommand{\biterrors}{M}
\newcommand{\datalaw}{\mathbb{P}}
\newcommand{\rewardsep}{\Delta}

\newcommand{\papertitle}{The Quadratic Price of Coverage in Forward KL Contextual Bandits}
\newcommand{\paperauthors}{Melihcan Erol and Chenghao Guo}
\newcommand{\paperaffiliation}{Massachusetts Institute of Technology}
\newcommand{\erolemail}{hsmerol@mit.edu}
\newcommand{\guoemail}{chenghao@mit.edu}
\newtheorem{theorem}{Theorem}
\newaliascnt{lemma}{theorem}
\newtheorem{lemma}[lemma]{Lemma}
\aliascntresetthe{lemma}
\crefname{lemma}{lemma}{lemmas}
\Crefname{lemma}{Lemma}{Lemmas}
\newaliascnt{corollary}{theorem}
\newtheorem{corollary}[corollary]{Corollary}
\aliascntresetthe{corollary}
\crefname{corollary}{corollary}{corollaries}
\Crefname{corollary}{Corollary}{Corollaries}
\newtheorem*{priorbound}{Theorem}
\theoremstyle{definition}
\newtheorem{definition}{Definition}
\crefname{definition}{definition}{definitions}
\Crefname{definition}{Definition}{Definitions}
\newaliascnt{example}{theorem}
\newtheorem{example}[example]{Example}
\aliascntresetthe{example}
\crefname{example}{example}{examples}
\Crefname{example}{Example}{Examples}

\theoremstyle{plain}
\newtheorem{appendixtheorem}{Theorem}[section]
\crefname{appendixtheorem}{theorem}{theorems}
\Crefname{appendixtheorem}{Theorem}{Theorems}
\newaliascnt{appendixlemma}{appendixtheorem}
\newtheorem{appendixlemma}[appendixlemma]{Lemma}
\aliascntresetthe{appendixlemma}
\crefname{appendixlemma}{lemma}{lemmas}
\Crefname{appendixlemma}{Lemma}{Lemmas}
\newaliascnt{appendixproposition}{appendixtheorem}
\newtheorem{appendixproposition}[appendixproposition]{Proposition}
\aliascntresetthe{appendixproposition}
\crefname{appendixproposition}{proposition}{propositions}
\Crefname{appendixproposition}{Proposition}{Propositions}
\theoremstyle{definition}
\newaliascnt{appendixexample}{appendixtheorem}
\newtheorem{appendixexample}[appendixexample]{Counterexample}
\aliascntresetthe{appendixexample}
\crefname{appendixexample}{counterexample}{counterexamples}
\Crefname{appendixexample}{Counterexample}{Counterexamples}

\tikzset{
 bregman surface/.style={line width=.65pt},
 bregman plane/.style={line width=.45pt},
 bregman hidden/.style={line width=.4pt,dash pattern=on 2.3pt off 2pt},
 bregman gap/.style={line width=.75pt}
}
\newcommand{\bregmansurfaceboundary}{%
 (-1.2,-0.6,0.864)
 plot[domain=-1.2:1.2,samples=40,variable=\t]
   ({\t},-0.6,{0.5*\t*\t+0.144})
 plot[domain=-0.6:0.6,samples=30,variable=\t]
   (1.2,{\t},{0.72+0.4*\t*\t})
 plot[domain=1.2:-1.2,samples=40,variable=\t]
   ({\t},0.6,{0.5*\t*\t+0.144})
 plot[domain=0.6:-0.6,samples=30,variable=\t]
   (-1.2,{\t},{0.72+0.4*\t*\t}) -- cycle
}
\newcommand{\bregmanplaneboundary}{%
 (-1.65,-0.9,0) -- (2.15,-0.9,0) --
 (2.15,0.9,0) -- (-1.65,0.9,0) -- cycle
}

%% file: refinements.tex
\section{Sharp curvature and confidence bounds}\label{app:extensions}

ChatGPT Astra derived the following refinements while examining the proofs
in this paper. The first two results build on the authors' 2024 arguments
in Appendix~\ref{app:original}. The last result extends the statistical
guarantee in \cref{thm:main}. The proofs in the main text and
Appendix~\ref{app:original} are independent of this appendix.

\subsection{The exact modulus for a fixed reference}\label{app:exact}

For a fixed positive reference distribution $\refdist$, taking
$\ratiofloor=\min_i\refdist_i$ in \cref{app:thm:ratio} gives the TV
modulus $4\min_i\refdist_i$ on the entire positive simplex. The proof of
\citet[Lemma~5.1]{zhao2026forward} also gives this lower bound under our
TV convention. The largest admissible modulus depends on the two
smallest masses because a perturbation of a probability vector must
move mass between coordinates.

\begin{appendixtheorem}[Exact TV modulus]\label{app:thm:exact}
Let $\alphabetdim\ge2$ and $\refdist\in\openpsimplex$. Write
$\refdist_{(1)}\le\refdist_{(2)}\le\cdots\le\refdist_{(\alphabetdim)}$
for its masses in increasing order, counting ties. The largest TV strong
convexity modulus of $\potential_{\refdist}(q)=\KL{\refdist}{q}$ on
$\openpsimplex$ is
\begin{equation}\label{eq:exact-tv}
 \boxed{\displaystyle
 \modulus_{\mathrm{TV}}(\refdist)=
    \left(\refdist_{(1)}^{1/3}+\refdist_{(2)}^{1/3}\right)^3.}
\end{equation}
\end{appendixtheorem}

\begin{proof}
By \cref{app:lem:criteria} and \eqref{eq:app:hessian}, the desired modulus
is the infimum of $\sum_i\refdist_i w_i^2/q_i^2$ over
$q\in\openpsimplex$ and tangent vectors $w$ with
$\inner{\ones}{w}=0$ and $\TVnorm{w}=1$.
For each such pair, H\"older's inequality gives
\[
 \sum_i\refdist_i^{1/3}|w_i|^{2/3}
 =\sum_i\left(\frac{\refdist_iw_i^2}{q_i^2}\right)^{1/3}q_i^{2/3}
 \le\left(\sum_i\frac{\refdist_iw_i^2}{q_i^2}\right)^{1/3}
       \left(\sum_iq_i\right)^{2/3}.
\]
Each of the positive and negative parts of $w$ has mass one. Since
$|w_i|^{2/3}\ge |w_i|$ for $|w_i|\le1$, each part contributes at least
the smallest $\refdist_i^{1/3}$ on its support to the sum on the left.
The two supports are disjoint, so the sum is at least
$\refdist_{(1)}^{1/3}+\refdist_{(2)}^{1/3}$. Cubing proves the lower bound.

For sharpness, let $i,j$ be distinct indices of the two smallest masses.
Set $a=\refdist_i^{1/3}$, $b=\refdist_j^{1/3}$ and take
\[
 w=e_i-e_j,\qquad
 q^0=\frac{a e_i+b e_j}{a+b},\qquad
 q^\varepsilon=(1-\varepsilon)q^0+\varepsilon\refdist,
 \quad 0<\varepsilon<1.
\]
Every $q^\varepsilon$ is in the positive simplex and $\TVnorm{w}=1$.
Only the two chosen coordinates contribute to the curvature, so
\[
 \lim_{\varepsilon\downarrow0}
 \sum_\ell\frac{\refdist_\ell w_\ell^2}{(q_\ell^\varepsilon)^2}
 =(a+b)^2\left(\frac{\refdist_i}{a^2}+\frac{\refdist_j}{b^2}\right)
 =(a+b)^3.
\]
This proves \eqref{eq:exact-tv} without evaluating the Hessian at a boundary point.
\end{proof}

For the reference in \cref{app:ex:positive}, the exact modulus is
$8\exeps$. For the binary reference in \cref{app:ex:necessity}, it tends
to one as $\exeps\downarrow0$. Thus the two examples in Appendix~\ref{app:original}
illustrate different limits of the same formula.

\subsection{Sharpness under a density ratio cap}\label{app:capped}
For normalized vectors, the weighted bound in \eqref{eq:app:weighted}
also follows from the criterion in \citet[Appendix~B.1, following (11)]{lugosi2022convex}
applied to $\phi(t)=-\log t$ on $0<t\le\budget$, where
$\phi''(t)\ge1/\budget^2$. The next result gives sharpness in both norms.

\begin{appendixproposition}[Best uniform constants]\label{app:prop:sharp}
Fix $\budget>1$. On $\covered{\budget}{\refdist}$ the largest moduli
for $\potential_{\refdist}$ valid uniformly over positive references and
finite alphabets are $4/\budget$ in TV and $1/\budget^2$ in
$\primalnorm{\refdist}{\cdot}$. Three coordinates suffice for sharpness.
\end{appendixproposition}

\begin{proof}
The bounds follow from \cref{app:thm:ratio} with
$\ratiofloor=1/\budget$ and from \eqref{eq:app:weighted}. For $1<t<\budget$ set
\[
 \refdist=\left(\frac1{2\budget},\frac1{2\budget},1-\frac1\budget\right),
 \quad q=\left(\frac{t}{2\budget},\frac{t}{2\budget},1-\frac{t}{\budget}\right),
 \quad w=(1,-1,0).
\]
All caps are slack, so $q\pm h w$ are feasible for small $h>0$.
The directional curvature is $4\budget/t^2$, while
$\TVnorm{w}^2=1$ and $\primalnorm{\refdist}{w}^2=4\budget$.
Divide by the respective squared norms and let $t\uparrow\budget$.
The resulting upper bounds on the moduli are $4/\budget$ and $1/\budget^2$.
\end{proof}

\newpage
\subsection{Confidence dependence in the tabular model}\label{app:confidence}

To extend \cref{cor:probability-lower} to varying failure probabilities,
let $D=SA$, $L=\log(1/\delta)$ and $m=\lfloor(A-1)/2\rfloor$.
As in \eqref{eq:minimax}, the learner knows the logger and $C$. Define
\begin{equation}\label{eq:confidence-risk}
 \minimax_{n,\delta}
 =\inf_{\estpolicy}\inf\left\{t\ge0:
 \sup_{\instance\in\modelclass(S,A,\eta,C)}
 \PP_{\instance}\{\regret(\estpolicy;\instance)>t\}\le\delta\right\}.
\end{equation}

\begin{appendixtheorem}[Minimax confidence bounds]\label{app:thm:confidence}
For $S\ge1$, $A\ge3$, $\eta,C\ge4$, $0<\delta\le1/16$ and
$n\ge\eta^2 C^3\max\{Sm,L\}$,
\begin{equation}\label{eq:confidence-bound}
 \boxed{\displaystyle
 \frac{\eta C^2(D+L)}{131072n}
 \ \le\ \minimax_{n,\delta}
 \ \le\ \frac{12\eta C^2(D+L)}{n}.}
\end{equation}
The lower bound holds even for Bernoulli observations.
\end{appendixtheorem}

\begin{proof}
\emph{Upper bound.}
Project the smoothed reward estimates in \cref{sec:upper} onto $[0,1]$
before optimizing over the same covered set. For each cell $i$, let $w_i$
be its logging probability, $N_i$ its count, $r_i^\circ$ its mean reward
and $e_i$ the projected estimate minus $r_i^\circ$.
By \eqref{eq:upper-weighted-risk} it suffices to control $\sum_iw_i e_i^2$.

Let $U=\{i:N_i<nw_i/2\}$. For any fixed subset $T$ of cells, the total
count $N_T$ is binomial with mass $w_T=\sum_{i\in T}w_i$, so Chernoff's
bound gives $\PP\{N_T<nw_T/2\}\le e^{-nw_T/8}$. If $U$ is nonempty,
$N_U<nw_U/2$. A union bound over the at most $2^D$ subsets with
$nw_T>8(D\log 2+\log(2/\delta))$ therefore gives, with probability
at least $1-\delta/2$,
\[
 n\sum_{i\in U}w_i e_i^2\le nw_U\le8(D\log 2+\log(2/\delta)).
\]
Given the design $X$, let $Z_i$ be the sum of the noise terms in cell
$i$ divided by $\sqrt{N_i}$, or zero for empty cells. These variables
are conditionally independent and $1$ subgaussian. For an independent
standard Gaussian $G$,
\[
 \EE[e^{Z_i^2/4}\mid X]=\EE[e^{GZ_i/\sqrt2}\mid X]
 \le\EE e^{G^2/4}=\sqrt2.
\]
Markov's inequality applied to $\prod_i e^{Z_i^2/4}$ gives
$\sum_i Z_i^2\le 2D\log2+4\log(2/\delta)$ with probability at least
$1-\delta/2$. For $i\notin U$, projection cannot increase the error, so
\[
 nw_i e_i^2
 \le 2N_i\frac{(1/2-r_i^\circ+\sqrt{N_i}Z_i)^2}{(N_i+1)^2}
 \le 1+4Z_i^2.
\]
Together the events give $n\sum_i w_i e_i^2\le(1+16\log2)D+24\log(2/\delta)
\le24(D+L)$ since $D\ge3$. Multiplying by $\eta C^2/(2n)$ proves
the upper bound with probability at least $1-\delta$.

\emph{Lower bound.}
For $D\ge L$, \cref{cor:probability-lower} suffices since
$1/5>\delta$ and $D+L\le2D$. For $D<L$ use the two constant sign arrays
in \eqref{eq:hard-family} and \eqref{eq:hard-rewards}, with
$\gamma=(\eta/32)\sqrt{C^3L/n}$. The proofs of
\cref{lem:hard-instances,lem:regret-sign-errors} apply since
$0<\gamma\le1/32$. All rare cells change, with total probability $1/C$
and mean difference $\Delta=4\gamma/[\eta C(1-\gamma^2)]$.
Thus the calculation in \eqref{eq:neighbor-kl} gives
\[
 \KL{\mathbb P_+^n}{\mathbb P_-^n}
 \le\frac{16n\Delta^2}{3C}
 \le\frac{4096n\gamma^2}{27\eta^2 C^3}
 =\frac{4L}{27}.
\]
Take a majority vote of the signs decoded in \cref{lem:regret-sign-errors},
breaking ties deterministically. If both testing errors were at most
$\delta$, the probabilities $p_+,p_-$ of a positive vote under the two
laws would satisfy $p_+\ge1-\delta$ and $p_-\le\delta$. Data processing
and the binary entropy bound $\log 2$ would give
\[
 \KL{\mathbb P_+^n}{\mathbb P_-^n}
 \ge\KL{\Ber(p_+)}{\Ber(p_-)}
 \ge (1-\delta)L-\log 2\ge 11L/16,
\]
a contradiction. Randomized estimators use the same decision kernel under
both laws. Thus under one hypothesis the vote is wrong with probability
greater than $\delta$. On this event $M\ge Sm/2$, so \eqref{eq:regret-hamming} gives
\[
 \regret(\estpolicy)
 \ge\frac{\gamma^2}{4\eta C(1+\gamma)^2}
 \ge\frac{3\eta C^2L}{16384n}
 \ge\frac{\eta C^2(D+L)}{131072n}.
\]
In both cases every smaller threshold fails on some instance, proving
\eqref{eq:confidence-bound}.
\end{proof}

%% file: main.bbl
\begin{thebibliography}{29}
\providecommand{\natexlab}[1]{#1}
\providecommand{\url}[1]{#1}
\csname url@samestyle\endcsname
\providecommand{\newblock}{\relax}
\providecommand{\bibinfo}[2]{#2}
\providecommand{\BIBentrySTDinterwordspacing}{\spaceskip=0pt\relax}
\providecommand{\BIBentryALTinterwordstretchfactor}{4}
\providecommand{\BIBentryALTinterwordspacing}{\spaceskip=\fontdimen2\font plus
\BIBentryALTinterwordstretchfactor\fontdimen3\font minus
  \fontdimen4\font\relax}
\providecommand{\BIBforeignlanguage}[2]{{%
\expandafter\ifx\csname l@#1\endcsname\relax
\typeout{** WARNING: IEEEtranN.bst: No hyphenation pattern has been}%
\typeout{** loaded for the language `#1'. Using the pattern for}%
\typeout{** the default language instead.}%
\else
\language=\csname l@#1\endcsname
\fi
#2}}
\providecommand{\BIBdecl}{\relax}
\BIBdecl

\bibitem[Lai and Robbins(1985)]{lai1985asymptotically}
\BIBentryALTinterwordspacing
T.~L. Lai and H.~Robbins, ``Asymptotically efficient adaptive allocation
  rules,'' \emph{Advances in Applied Mathematics}, vol.~6, no.~1, pp. 4--22,
  1985. [Online]. Available:
  \url{https://www.sciencedirect.com/science/article/pii/0196885885900028}
\BIBentrySTDinterwordspacing

\bibitem[Li et~al.(2010)Li, Chu, Langford, and Schapire]{li2010contextual}
\BIBentryALTinterwordspacing
L.~Li, W.~Chu, J.~Langford, and R.~E. Schapire, ``A contextual-bandit approach
  to personalized news article recommendation,'' in \emph{Proceedings of the
  19th International Conference on World Wide Web}.\hskip 1em plus 0.5em minus
  0.4em\relax ACM, 2010, pp. 661--670. [Online]. Available:
  \url{https://arxiv.org/abs/1003.0146}
\BIBentrySTDinterwordspacing

\bibitem[Dud{\'i}k et~al.(2011)Dud{\'i}k, Langford, and Li]{dudik2011doubly}
\BIBentryALTinterwordspacing
M.~Dud{\'i}k, J.~Langford, and L.~Li, ``Doubly robust policy evaluation and
  learning,'' in \emph{Proceedings of the 28th International Conference on
  Machine Learning}.\hskip 1em plus 0.5em minus 0.4em\relax Omnipress, 2011,
  pp. 1097--1104. [Online]. Available:
  \url{https://icml.cc/2011/papers/554_icmlpaper.pdf}
\BIBentrySTDinterwordspacing

\bibitem[Swaminathan and Joachims(2015)]{swaminathan2015counterfactual}
\BIBentryALTinterwordspacing
A.~Swaminathan and T.~Joachims, ``Counterfactual risk minimization: Learning
  from logged bandit feedback,'' in \emph{Proceedings of the 32nd International
  Conference on Machine Learning}, ser. Proceedings of Machine Learning
  Research, vol.~37.\hskip 1em plus 0.5em minus 0.4em\relax PMLR, 2015, pp.
  814--823. [Online]. Available:
  \url{https://proceedings.mlr.press/v37/swaminathan15.html}
\BIBentrySTDinterwordspacing

\bibitem[Stiennon et~al.(2020)Stiennon, Ouyang, Wu, Ziegler, Lowe, Voss,
  Radford, Amodei, and Christiano]{stiennon2020learning}
\BIBentryALTinterwordspacing
N.~Stiennon, L.~Ouyang, J.~Wu, D.~M. Ziegler, R.~Lowe, C.~Voss, A.~Radford,
  D.~Amodei, and P.~Christiano, ``Learning to summarize from human feedback,''
  in \emph{Advances in Neural Information Processing Systems}, vol.~33.\hskip
  1em plus 0.5em minus 0.4em\relax Curran Associates, Inc., 2020. [Online].
  Available:
  \url{https://proceedings.neurips.cc/paper_files/paper/2020/file/1f89885d556929e98d3ef9b86448f951-Paper.pdf}
\BIBentrySTDinterwordspacing

\bibitem[Ouyang et~al.(2022)Ouyang, Wu, Jiang, Almeida, Wainwright, Mishkin,
  Zhang, Agarwal, Slama, Ray, Schulman, Hilton, Kelton, Miller, Simens, Askell,
  Welinder, Christiano, Leike, and Lowe]{ouyang2022training}
\BIBentryALTinterwordspacing
L.~Ouyang, J.~Wu, X.~Jiang, D.~Almeida, C.~L. Wainwright, P.~Mishkin, C.~Zhang,
  S.~Agarwal, K.~Slama, A.~Ray, J.~Schulman, J.~Hilton, F.~Kelton, L.~Miller,
  M.~Simens, A.~Askell, P.~Welinder, P.~Christiano, J.~Leike, and R.~Lowe,
  ``Training language models to follow instructions with human feedback,'' in
  \emph{Advances in Neural Information Processing Systems}, vol.~35.\hskip 1em
  plus 0.5em minus 0.4em\relax Curran Associates, Inc., 2022. [Online].
  Available:
  \url{https://proceedings.neurips.cc/paper_files/paper/2022/file/b1efde53be364a73914f58805a001731-Paper-Conference.pdf}
\BIBentrySTDinterwordspacing

\bibitem[Rafailov et~al.(2023)Rafailov, Sharma, Mitchell, Ermon, Manning, and
  Finn]{rafailov2023direct}
\BIBentryALTinterwordspacing
R.~Rafailov, A.~Sharma, E.~Mitchell, S.~Ermon, C.~D. Manning, and C.~Finn,
  ``Direct preference optimization: Your language model is secretly a reward
  model,'' in \emph{Advances in Neural Information Processing Systems},
  vol.~36.\hskip 1em plus 0.5em minus 0.4em\relax Curran Associates, Inc.,
  2023. [Online]. Available:
  \url{https://proceedings.neurips.cc/paper_files/paper/2023/file/a85b405ed65c6477a4fe8302b5e06ce7-Paper-Conference.pdf}
\BIBentrySTDinterwordspacing

\bibitem[Shao et~al.(2024)Shao, Wang, Zhu, Xu, Song, Bi, Zhang, Zhang, Li, Wu,
  and Guo]{shao2024deepseekmath}
\BIBentryALTinterwordspacing
Z.~Shao, P.~Wang, Q.~Zhu, R.~Xu, J.~Song, X.~Bi, H.~Zhang, M.~Zhang, Y.~K. Li,
  Y.~Wu, and D.~Guo, ``{DeepSeekMath}: Pushing the limits of mathematical
  reasoning in open language models,'' 2024, arXiv:2402.03300. [Online].
  Available: \url{https://arxiv.org/abs/2402.03300}
\BIBentrySTDinterwordspacing

\bibitem[Wang et~al.(2024)Wang, Jiang, Yang, Liu, and
  Chen]{wang2024beyondreversekl}
\BIBentryALTinterwordspacing
C.~Wang, Y.~Jiang, C.~Yang, H.~Liu, and Y.~Chen, ``Beyond reverse {KL}:
  Generalizing direct preference optimization with diverse divergence
  constraints,'' in \emph{International Conference on Learning
  Representations}, 2024. [Online]. Available:
  \url{https://proceedings.iclr.cc/paper_files/paper/2024/hash/2b1d1e5affe5fdb70372cd90dd8afd49-Abstract-Conference.html}
\BIBentrySTDinterwordspacing

\bibitem[Zhao et~al.(2026{\natexlab{a}})Zhao, Ji, Zhao, and
  Gu]{zhao2026forward}
\BIBentryALTinterwordspacing
Q.~Zhao, K.~Ji, H.~Zhao, and Q.~Gu, ``Fast rates for offline contextual bandits
  with {Forward-KL} regularization under {Single-Policy} concentrability,'' in
  \emph{Advances in Neural Information Processing Systems}, 2026,
  arXiv:2605.09214v3. [Online]. Available:
  \url{https://arxiv.org/abs/2605.09214}
\BIBentrySTDinterwordspacing

\bibitem[Rashidinejad et~al.(2021)Rashidinejad, Zhu, Ma, Jiao, and
  Russell]{rashidinejad2021bridging}
\BIBentryALTinterwordspacing
P.~Rashidinejad, B.~Zhu, C.~Ma, J.~Jiao, and S.~J. Russell, ``Bridging offline
  reinforcement learning and imitation learning: A tale of pessimism,'' in
  \emph{Advances in Neural Information Processing Systems}, vol.~34.\hskip 1em
  plus 0.5em minus 0.4em\relax Curran Associates, Inc., 2021, pp.
  11\,702--11\,716. [Online]. Available:
  \url{https://proceedings.neurips.cc/paper/2021/hash/60ce36723c17bbac504f2ef4c8a46995-Abstract.html}
\BIBentrySTDinterwordspacing

\bibitem[Zhan et~al.(2022)Zhan, Huang, Huang, Jiang, and
  Lee]{zhan2022singlepolicy}
\BIBentryALTinterwordspacing
W.~Zhan, B.~Huang, A.~Huang, N.~Jiang, and J.~Lee, ``Offline reinforcement
  learning with realizability and single-policy concentrability,'' in
  \emph{Proceedings of Thirty Fifth Conference on Learning Theory}, ser.
  Proceedings of Machine Learning Research, vol. 178.\hskip 1em plus 0.5em
  minus 0.4em\relax PMLR, 2022, pp. 2730--2775. [Online]. Available:
  \url{https://proceedings.mlr.press/v178/zhan22a.html}
\BIBentrySTDinterwordspacing

\bibitem[Aminian et~al.(2025)Aminian, Asadi, Shenfeld, and
  Mroueh]{aminian2025multireference}
\BIBentryALTinterwordspacing
G.~Aminian, A.~R. Asadi, I.~Shenfeld, and Y.~Mroueh, ``{KL}-regularized {RLHF}
  with multiple reference models: Exact solutions and sample complexity,'' in
  \emph{Advances in Neural Information Processing Systems}, vol.~38, 2025.
  [Online]. Available:
  \url{https://proceedings.nips.cc/paper_files/paper/2025/hash/929a633a55ffa324f619f9d804b5067d-Abstract-Conference.html}
\BIBentrySTDinterwordspacing

\bibitem[Tang and Munos(2025)]{tang2025klgradients}
\BIBentryALTinterwordspacing
Y.~Tang and R.~Munos, ``On a few pitfalls in {KL} divergence gradient
  estimation for {RL},'' 2025, arXiv:2506.09477. [Online]. Available:
  \url{https://arxiv.org/abs/2506.09477}
\BIBentrySTDinterwordspacing

\bibitem[Tiapkin et~al.(2023)Tiapkin, Belomestny, Calandriello, Moulines,
  Munos, Naumov, Perrault, Tang, Valko, and Menard]{tiapkin2023fastrates}
\BIBentryALTinterwordspacing
D.~Tiapkin, D.~Belomestny, D.~Calandriello, E.~Moulines, R.~Munos, A.~Naumov,
  P.~Perrault, Y.~Tang, M.~Valko, and P.~Menard, ``Fast rates for maximum
  entropy exploration,'' in \emph{Proceedings of the 40th International
  Conference on Machine Learning}, ser. Proceedings of Machine Learning
  Research, vol. 202.\hskip 1em plus 0.5em minus 0.4em\relax PMLR, 2023, pp.
  34\,161--34\,221. [Online]. Available:
  \url{https://proceedings.mlr.press/v202/tiapkin23a.html}
\BIBentrySTDinterwordspacing

\bibitem[Zhao et~al.(2025)Zhao, Ye, Gu, and Zhang]{zhao2025sharpkl}
\BIBentryALTinterwordspacing
H.~Zhao, C.~Ye, Q.~Gu, and T.~Zhang, ``Sharp analysis for {KL}-regularized
  contextual bandits and {RLHF},'' in \emph{Advances in Neural Information
  Processing Systems}, vol.~38, 2025. [Online]. Available:
  \url{https://proceedings.neurips.cc/paper_files/paper/2025/hash/9b04b2d8c488ed1e943401dcdd927216-Abstract-Conference.html}
\BIBentrySTDinterwordspacing

\bibitem[Zhao et~al.(2026{\natexlab{b}})Zhao, Ji, Zhao, Zhang, and
  Gu]{zhao2026fdivergence}
\BIBentryALTinterwordspacing
Q.~Zhao, K.~Ji, H.~Zhao, T.~Zhang, and Q.~Gu, ``Towards a sharp analysis of
  offline policy learning for {$f$}-divergence-regularized contextual
  bandits,'' in \emph{International Conference on Learning Representations},
  2026. [Online]. Available:
  \url{https://proceedings.iclr.cc/paper_files/paper/2026/hash/be56636680ed20a43fe654e528193212-Abstract-Conference.html}
\BIBentrySTDinterwordspacing

\bibitem[Ji et~al.(2026)Ji, Di, Zhao, Zhao, and Gu]{ji2026offline}
\BIBentryALTinterwordspacing
K.~Ji, Q.~Di, H.~Zhao, Q.~Zhao, and Q.~Gu, ``On the optimal sample complexity
  of offline multi-armed bandits with {KL} regularization,'' 2026,
  arXiv:2605.02141. [Online]. Available: \url{https://arxiv.org/abs/2605.02141}
\BIBentrySTDinterwordspacing

\bibitem[Wang et~al.(2026)Wang, Hong, and Wang]{wang2026greedy}
\BIBentryALTinterwordspacing
Z.~Wang, H.~Hong, and H.~Wang, ``When greedy sampling explores:
  {KL}-regularized contextual bandits without eluder-dimension dependence,''
  2026, arXiv:2609.13564. [Online]. Available:
  \url{https://arxiv.org/abs/2609.13564}
\BIBentrySTDinterwordspacing

\bibitem[Wang and Zhang(2026)]{wang2026inference}
\BIBentryALTinterwordspacing
Z.~Wang and Z.~Zhang, ``Regret, regularization, and inference: A
  three-dimensional trade-off in online experimental design,'' 2026,
  arXiv:2612.14199v1. [Online]. Available:
  \url{https://arxiv.org/abs/2612.14199}
\BIBentrySTDinterwordspacing

\bibitem[Hao et~al.(2026)Hao, Jiang, and Qiu]{hao2026offlineq}
\BIBentryALTinterwordspacing
Y.~Hao, G.~Jiang, and S.~Qiu, ``Fast rates for offline {Q}-learning with {KL}
  regularization,'' 2026, arXiv:2610.18839. [Online]. Available:
  \url{https://arxiv.org/abs/2610.18839}
\BIBentrySTDinterwordspacing

\bibitem[Liu(2026{\natexlab{a}})]{liu2026sharp}
\BIBentryALTinterwordspacing
A.~Liu, ``Sharp sample complexity of {KL}-regularized reinforcement learning,''
  2026, arXiv:2611.13480v1. [Online]. Available:
  \url{https://arxiv.org/abs/2611.13480}
\BIBentrySTDinterwordspacing

\bibitem[Liu(2026{\natexlab{b}})]{liu2026offline}
\BIBentryALTinterwordspacing
A.~Liu, ``Offline {KL}-regularized reinforcement learning with stochastic
  transitions,'' 2026, arXiv:2611.17603v1. [Online]. Available:
  \url{https://arxiv.org/abs/2611.17603}
\BIBentrySTDinterwordspacing

\bibitem[Di et~al.(2026)Di, Li, Ji, Zhang, Zhao, and Gu]{di2026distillation}
\BIBentryALTinterwordspacing
Q.~Di, X.~Li, K.~Ji, C.~Zhang, H.~Zhao, and Q.~Gu, ``Understanding off- vs
  on-policy distillation: A tale of distinct training objectives,'' 2026,
  arXiv:2609.38666. [Online]. Available: \url{https://arxiv.org/abs/2609.38666}
\BIBentrySTDinterwordspacing

\bibitem[Strauss et~al.(2026)Strauss, Fowl, and Razin]{strauss2026which}
\BIBentryALTinterwordspacing
H.~Strauss, L.~Fowl, and N.~Razin, ``Which tokens, in what order, and how fast?
  a theoretical analysis of on-policy distillation objectives,'' 2026,
  arXiv:2611.23397v1. [Online]. Available:
  \url{https://arxiv.org/abs/2611.23397}
\BIBentrySTDinterwordspacing

\bibitem[Bregman(1967)]{bregman1967}
\BIBentryALTinterwordspacing
L.~M. Bregman, ``The relaxation method of finding the common point of convex
  sets and its application to the solution of problems in convex programming,''
  \emph{USSR Computational Mathematics and Mathematical Physics}, vol.~7,
  no.~3, pp. 200--217, 1967. [Online]. Available:
  \url{https://doi.org/10.1016/0041-5553(67)90040-7}
\BIBentrySTDinterwordspacing

\bibitem[Lee et~al.(2026)Lee, Kim, Yun, and Yun]{lee2026looking}
\BIBentryALTinterwordspacing
J.~Lee, Y.~Kim, C.~Yun, and S.-Y. Yun, ``Looking through the mirror:
  Minimax-optimal regularized regrets in online learning and bandits,'' in
  \emph{Advances in Neural Information Processing Systems}, 2026. [Online].
  Available: \url{https://openreview.net/forum?id=gxjUmgllX0}
\BIBentrySTDinterwordspacing

\bibitem[Polyanskiy(2024)]{polyanskiy2024communication}
Y.~Polyanskiy, Private communication, 2024.

\bibitem[Lugosi and Neu(2022)]{lugosi2022convex}
\BIBentryALTinterwordspacing
G.~Lugosi and G.~Neu, ``Generalization bounds via convex analysis,'' in
  \emph{Proceedings of the 35th Conference on Learning Theory}, ser.
  Proceedings of Machine Learning Research, vol. 178.\hskip 1em plus 0.5em
  minus 0.4em\relax PMLR, 2022, pp. 3524--3546. [Online]. Available:
  \url{https://proceedings.mlr.press/v178/lugosi22a.html}
\BIBentrySTDinterwordspacing

\end{thebibliography}
